\documentclass[letterpaper,journal]{IEEEtran}
\ifdefined\pdfsuppresswarningpagegroup
\fi
\usepackage{amsmath,amsfonts,amssymb}
\usepackage{array}
\usepackage{textcomp}
\usepackage{stfloats}
\usepackage{url}
\usepackage{xurl}
\usepackage{graphicx}
\graphicspath{{media/}}
\usepackage{cite}
\usepackage{booktabs}
\usepackage{multirow}
\usepackage{placeins}
\usepackage[table]{xcolor}
\usepackage{hyperref}
\hypersetup{hidelinks}
\usepackage{fancyvrb}
\newcommand{\adj}{$^{\dagger}$}

\begin{document}

\title{Vector Graphics Generation: Structured Visual Program Synthesis, Editing, and Evaluations}

\author{Meng Lou, Linwei Chen, Qijia Tian, Yizhou Yu,~\IEEEmembership{Fellow,~IEEE}, and Hong-Yu Zhou,~\IEEEmembership{Member,~IEEE}
\thanks{Meng Lou, Linwei Chen, Qijia Tian, and Yizhou Yu are with the School of Computing and Data Science, The University of Hong Kong, Hong Kong SAR, China (E-mail: {loumeng@connect.hku.hk}; {chenlinwei.ai@gmail.com}; {u3577272@connect.hku.hk}; {yizhouy@acm.org});
Hong-Yu Zhou is with the School of Biomedical Engineering, Tsinghua Medicine, Tsinghua University, Beijing, China (E-mail: hongyu.zhou.ai@gmail.com).
Meng Lou, Linwei Chen, and Qijia Tian contributed equally to this work.
Corresponding authors: Hong-Yu Zhou, Yizhou Yu, and Linwei Chen.}%
}

\maketitle

\begin{abstract}
Scalable Vector Graphics (SVG) and related vector formats encode images as editable, resolution-independent programs used across digital design, scientific communication, document authoring, and user interfaces. Generative models have changed how such programs are produced, from differentiable inverse rendering and diffusion-guided optimization to language models that write SVG code and agents that plan, render, inspect, and revise their own output. This survey treats SVG generation as structured visual program synthesis. A generated SVG is useful only if it parses, renders the intended content, keeps a compact and editable source, and meets the needs of its target domain. We classify the reviewed methods along four axes, namely task, generation mechanism, feedback loop, and application domain. Using this classification, we review the main method families across generation, recovery, editing, and animation, alongside the datasets and benchmarks of the field. We describe the evaluation metrics in current use together with what each can and cannot detect, and we organize recurring failure modes into a minimum reporting standard. We close with open problems in long-context SVG modeling, scientific figure generation, editability evaluation, and animation.
\end{abstract}


\section{Introduction}
\label{sec:introduction}
Vector graphics describe an image as a set of geometric primitives, text elements, and style attributes that can each be inspected and edited, whereas a raster image stores only sampled colors on a pixel grid \cite{fundamentalsComputerGraphics21,smoothVectorGraphicsSurvey22}. Scalable Vector Graphics (SVG) is the W3C XML language for such content \cite{svg11,svg2,quint03}. Because an SVG file is source code, generating one differs from generating an image. The output must be a valid program, its rendering must show the intended content, and its source must stay compact enough to be edited in downstream tools \cite{diffvg20,starvector25,omnisvg25}.

The difference from pixel-space image synthesis goes beyond a change of format. Denoising and latent diffusion models have set strong baselines for semantic coverage and visual realism in raster generation \cite{ddpm20,latentdiffusion22,glide22,imagen22,dalle2_22}. SVG generation inherits those expectations and adds constraints from program syntax, continuous coordinates, the document hierarchy, rendering order, and task-specific semantics. In design and scientific work, a generated SVG can therefore fail not only through a poor rendering but also through invalid XML, redundant paths, illegible text, broken grouping, or a diagram with wrong relations \cite{svgenius25,SGPGenBench25,diagrambench25}.

\begin{figure*}[t]
\centering
\includegraphics[width=\textwidth]{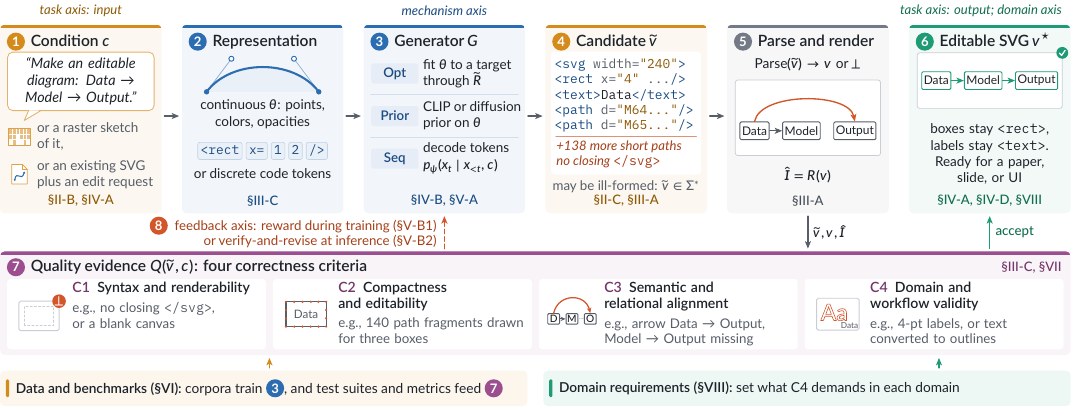}
\caption{Running example and map of the survey. A request for an editable three-box diagram passes through six stages: the condition $c$ (1), the representation that the generator reads and writes (2), the generation mechanism (3), the raw candidate $\tilde v$, which may be ill-formed (4), parsing and rendering (5), and, once accepted, the editable program $v^\star$ (6). The quality evidence $Q(\tilde v,c)$ (7) checks four criteria, and each cell shows one typical failure. Feedback (8) returns evidence to the generator during training or at inference. Datasets and benchmarks supply training data and test suites, and domain requirements specify the requirements of criterion C4. Section numbers mark where each stage is discussed, and the four taxonomy axes of Section~\ref{sec:taxonomy} attach to stages 1 and 6 (task), 3 (mechanism), 8 (feedback), and 6 with C4 (domain). The same color code is used in all figures: orange for input and candidates, blue for mechanisms, vermillion and dashed lines for feedback, green for accepted output and settings, purple for evaluation, and gray for neutral steps.}
\label{fig:scenario}
\end{figure*}

A simple request illustrates these four failure modes. Suppose a researcher asks for an editable diagram with three labeled boxes, Data, Model, and Output, joined by arrows (Fig.~\ref{fig:scenario}). A text-to-image model can paint a convincing picture of this diagram, but the researcher needs a file in which each box is a shape, each label is text, and each arrow links the right pair of boxes. A generated SVG can fail this request in four distinct ways. A file may fail to parse. A rendered result may be correct while the three boxes are drawn with, for example, 140 short path fragments, which makes them tedious to edit. A compact file may still connect the wrong boxes. A correct picture may be unusable in a paper because its labels are four points high or have been converted to outlines. These four failures correspond to the four correctness criteria used throughout this survey (Section~\ref{sec:criteria}), and none of them is reliably detected by comparing rendered pixels with a reference \cite{svgenius25,SGPGenBench25,diagrambench25}.

Methods for SVG generation have developed from three base generation mechanisms, to which feedback loops were later added (Fig.~\ref{fig:timeline}). Differentiable rasterization made it possible to fit vector parameters to a target image by gradient descent \cite{diffvg20,im2vec21,layerwise22}. Score distillation then transferred the knowledge of raster diffusion models to vector parameters, so that a text prompt could drive vector optimization without paired data \cite{dreamfusion23,vectorfusion23,diffsketcher23,svgdreamer24}. Language models trained on SVG code write the source directly \cite{iconshop23,starvector25,omnisvg25,svgen25,vhector25}, building on transformer and multimodal language modeling \cite{transformer17,gpt3_20,instructgpt22,flamingo22,blip2_23}. Most recently, systems feed rendered results back into training or inference, either as reinforcement-learning rewards or through agents that verify and revise their output \cite{starvector_rl25,renderloop26,introsvg26,diagrambench25,autofigure26}. Each route handles some of the four failures well and leaves others to later stages.

Large corpora such as SVG-Stack \cite{starvector25}, SVG-1M \cite{svgen25}, MMSVG-2M \cite{omnisvg25}, HeisenVec \cite{vhector25}, and UniSVG \cite{unisvg25} support training, and recent benchmarks show why visual similarity is not enough. SGP-GenBench tests symbolic constraints such as numeracy and spatial relations \cite{SGPGenBench25}, SVGauge calibrates text-to-SVG evaluation against human judgments \cite{svgauge25}, SVGloo measures how much each element contributes \cite{zhu2026structural}, and SVGenius and DiagramBench expose broader failures on SVG and diagram tasks \cite{svgenius25,diagrambench25}. A generator should therefore be judged not only on how its rendering looks but also on whether its output can be inspected, edited, and checked.

Existing reviews cover LLM-based SVG processing \cite{llmsvgsurvey25}, text-guided vector generation \cite{surveyieee24}, graphic design intelligence \cite{huang2023survey,aigdSurvey25}, smooth vector graphics \cite{smoothVectorGraphicsSurvey22}, and layout generation \cite{layoutGenerationSurvey23,graphicLayoutGeneration24}, and Section~\ref{sec:related_surveys} compares their scope with ours. This survey studies SVG generation as structured visual program synthesis and examines methods, data, benchmarks, metrics, failure modes, and domain requirements against one set of criteria. This survey makes four contributions: (1) a program model that separates the raw candidate, the parsed program, its rendering, and the quality evidence, together with four correctness criteria derived from the failures each stage can produce (Section~\ref{sec:svg_program}), (2) a taxonomy with four classification axes, namely task, mechanism, feedback loop, and domain, and an explicit rule for non-SVG formats, applied to all 58 methods reviewed (Section~\ref{sec:taxonomy} and Table~\ref{tab:method_matrix}), (3) a review of the method families organized by these axes, with cross-paper conclusions given as seven propositions (Section~\ref{sec:methods}) and an analysis of datasets and benchmarks (Section~\ref{sec:data_benchmarks}), and (4) a description of the evaluation metrics in current use, a failure taxonomy that links each failure to the evidence needed to detect it, and a minimum reporting standard (Section~\ref{sec:evaluation_failure}).

Fig.~\ref{fig:scenario} maps the survey by following the diagram request from the condition to an accepted SVG, with each stage labeled by the section that discusses it.

\section{Background and Scope}
\label{sec:background_scope}

Before comparing methods, we fix the object of generation. An SVG generation system produces a structured source, and the image that can be displayed is only one observable consequence of that source. The distinction matters for method design, failure diagnosis, and evaluation alike \cite{svg11,svg2,quint03,svgenius25,SGPGenBench25}. Throughout the survey, SVG 1.1 Second Edition is the stable standards baseline, and SVG 2 is treated as an evolving Candidate Recommendation that has not replaced it \cite{svg11,svg2}. This section defines the program, the task settings, the scope boundary, the relation to earlier surveys, and the review protocol.

\subsection{SVG as an Editable Visual Program}
\label{sec:svg_basics}

An SVG document is an XML element tree. Container elements such as \texttt{<svg>}, \texttt{<g>}, \texttt{<defs>}, and \texttt{<use>} set the hierarchy, the coordinate systems, and reuse. Shape and path elements carry geometry as numeric attributes, text elements carry editable strings, and style properties are inherited through the CSS cascade. A renderer draws elements in document order, so later elements cover earlier ones \cite{svg11,svg2,quint03,fundamentalsComputerGraphics21}.

For the running example of Fig.~\ref{fig:scenario}, an accepted program could read as follows, with attributes abbreviated:\par
\begin{Verbatim}[frame=single,fontsize=\scriptsize,framesep=2.5pt,framerule=0.4pt]
<svg viewBox="0 0 240 60">
  <defs><marker id="arrow">...</marker></defs>
  <g id="data"><rect .../><text ...>Data</text></g>
  <g id="model">...</g>  <g id="output">...</g>
  <path d="M64 30 H86" marker-end="url(#arrow)"/>
  <path d="M144 30 H166" marker-end="url(#arrow)"/>
</svg>
\end{Verbatim}
\noindent Each box is a group holding a shape and a text label, the arrowhead is defined once in \texttt{<defs>} and reused, and each arrow is a short path. Changing a label, recoloring a box, or moving a node touches a single group, and the failures shown in Fig.~\ref{fig:scenario} break exactly these properties.
This structure is why failures in SVG generation come in layers. A document can be malformed XML, render blank because its elements are hidden or off-canvas, contain redundant geometry, mismatch the prompt, or violate a domain convention such as legible labels \cite{svgenius25,SGPGenBench25,diagrambench25}.

\subsection{Task Settings}
\label{sec:tasks}

We define tasks only by their input and output, which keeps them separate from the application domain (Section~\ref{sec:axis_domain}), and four settings cover the methods reviewed here \cite{svgenius25,internsvg26}. \textbf{Text-to-SVG generation} maps a natural-language prompt, or a structured specification such as a long scientific text, to an SVG \cite{vectorfusion23,svgdreamer24,starvector25,omnisvg25,svgen25,autofigure26}. \textbf{Image-to-SVG generation} maps a raster image to an SVG whose rendering reconstructs it, including the recovery of figures, slides, and documents \cite{diffvg20,im2vec21,layerwise22,easyvec25,vfig26,slider25}. Image vectorization is classically treated as the inverse of rasterization: rasterization turns a vector description into pixels, and vectorization recovers a vector description from pixels \cite{smoothVectorGraphicsSurvey22}. We keep this view and include vectorization in SVG generation because its result is judged as a program, by its path count, grouping, and editability, and not only by how closely its rendering matches the input. \textbf{SVG-to-SVG transformation} takes an existing or partial SVG and an instruction and returns a revised SVG that makes the requested change and preserves the rest. It covers editing, completion, and the animation of a given graphic \cite{chat2svg25,wang2025robosvg,vanim26}. \textbf{SVG understanding and evaluation} takes an SVG and returns captions, answers, scores, or diagnoses \cite{svgenius25,SGPGenBench25,svgauge25,zhu2026structural}. We list it as a task because several benchmarks and evaluators make it their primary output, and it also supplies the quality evidence for the other three settings.

\subsection{Scope Boundary}
\label{sec:scope}

The core scope contains methods whose output, intermediate representation, supervision target, or evaluated object is an SVG program \cite{svg11,svg2}. Several neighboring areas share the structure of writing a program, rendering it, and checking the result, but use another output language. TikZ and related diagram languages compile code into figures \cite{automatikz24,detikzify24,tikzero25,diagrambench25}, Lottie encodes animation as JSON keyframes \cite{lottiegpt26}, and layout models output trees of bounding boxes \cite{layoutGenerationSurvey23,graphicLayoutGeneration24,layoutgan19,layouttransformer21,blt22}. Some scientific-illustration agents render a final raster image after an intermediate SVG or HTML layout stage \cite{autofigure26}, and scene agents write Blender or slide programs \cite{viga26}. We apply one rule to all of them. An adjacent system is included only when it informs an SVG question that SVG-native work has not yet answered, for example how relation checkers or keyframe structure affect quality. It is marked with \adj{} in every table and figure, and it is never the sole support for a claim about SVG itself, including the propositions of Section~\ref{sec:methods_synthesis}. Raster generation and image editing appear only as background \cite{ddpm20,latentdiffusion22,editgan21,dragdiffusion24}, and document and interface resources are cited where SVG recovery inherits their requirements, such as layout regions, reading order, and screen semantics \cite{publaynet19,doclaynet22,layoutparser21,layoutlmv3_22,donut22,rico17,screen2words21,screen2vec21}.

\subsection{Related Surveys}
\label{sec:related_surveys}

Table~\ref{tab:related_surveys} compares the scope of six groups of related surveys. The LLM-SVG review \cite{llmsvgsurvey25} is closest to ours and organizes SVG generation, editing, and understanding around language-model pipelines. Relative to that review, the present survey adds a correctness model with four criteria, a separate treatment of feedback loops including reinforcement learning, a taxonomy applied to every reviewed method, and an evaluation framework with metric definitions and a minimum reporting standard.

\begin{table*}[t]
\centering
\caption{Coverage of related surveys relative to the present survey.}
\label{tab:related_surveys}
\footnotesize
\setlength{\tabcolsep}{4.2pt}
\renewcommand{\arraystretch}{1.04}
\begin{tabular}{@{}>{\raggedright\arraybackslash}p{0.17\textwidth}>{\raggedright\arraybackslash}p{0.22\textwidth}>{\raggedright\arraybackslash}p{0.26\textwidth}>{\raggedright\arraybackslash}p{0.27\textwidth}@{}}
\toprule
Survey / source & Focus & SVG/vector role & Relation to this survey \\
\midrule
LLM-SVG review, arXiv 2025 \cite{llmsvgsurvey25} & SVG generation, editing, and understanding with LLMs & SVG is the primary output and evaluation target & Complementary, focused on language-model pipelines \\
Text-guided vector review, ICNC-FSKD 2025 \cite{surveyieee24} & Text-conditioned vector graphics generation & SVG and vector formats as generation targets & Complementary, covering text-to-vector methods \\
Graphic design intelligence, arXiv 2023 \cite{huang2023survey} & AI for design representation, understanding, and generation & Vector graphics as one component of a design vocabulary & Broader design scope \\
AI-driven graphic design, J. Imaging 2025 \cite{aigdSurvey25} & AI across design elements, layouts, and workflows & Design outputs include but extend beyond SVG & Broader design scope \\
Smooth vector graphics, TVCG 2024 \cite{smoothVectorGraphicsSurvey22} & Content-creation pipeline of smooth vector graphics: representation, creation, rasterization, and image vectorization & Mesh-based and curve-based smooth representations, with SVG discussed as part of the mesh-based representations & Foundational for representation and vectorization, complemented here by learned generation, editing, and evaluation \\
Layout generation, Inf. Fusion 2023 / CSCWD 2024 \cite{layoutGenerationSurvey23,graphicLayoutGeneration24} & Spatial layout generation, aesthetics, and composition & Layout as a structured output with an indirect vector role & Background for document, UI, and diagram domains \\
\bottomrule
\end{tabular}
\end{table*}

\subsection{Review Protocol and Publication Status}
\label{sec:methodology}

\textit{Search.} The search spanned IEEE Xplore, ACM Digital Library, OpenReview, and arXiv (January 2020 to May 2026). Query terms included ``SVG'', ``vector graphics'', ``vectorization'', ``differentiable rendering'', ``score distillation'', ``autoregressive SVG'', ``diagram generation'', ``scientific figure generation'', ``vector animation'', and ``editable graphics program''.

\textit{Corpus.} Tables~\ref{tab:method_matrix} and~\ref{tab:dataset_benchmark_matrix} list the 58 methods and 24 resources reviewed in this survey, which we refer to as the corpus. Every value of the four axes occurs in at least one row of Table~\ref{tab:method_matrix}, Section~\ref{sec:axis_coverage} reports which values and combinations rest on few methods, and all counts below refer to this corpus.

\textit{Inclusion.} A work is included if it generates, edits, evaluates, or provides data for an editable vector program and SVG is its output, intermediate representation, supervision target, or evaluated object. Raster-only generation, raster-only editing, and layout models that output bounding boxes fall outside this criterion and are cited only as background. Work that renders or stores SVG without generating, editing, or evaluating it is excluded. Adjacent-format work is included only under the rule of Section~\ref{sec:scope}. Earlier works are cited only for specific roles: Potrace as the tracing baseline \cite{potrace03}, Prodirect Manipulation and Sketch-n-Sketch as early bidirectional editing systems \cite{prodirect16,sketchnsketch19}, and the W3C standards as the format definition \cite{svg11,svg2}.

\textit{Classification.} Every included method receives a value on each axis of Section~\ref{sec:taxonomy}, and more than one value when it spans several tasks or combines two mechanisms, feedback types, or domains. Table~\ref{tab:method_matrix} lists all 58 classified methods, and Section~\ref{sec:methods} discusses each of them in the subsection given in the table. Table~\ref{tab:dataset_benchmark_matrix} lists the datasets, benchmarks, and evaluators. Of the 58 methods, 51 produce SVG and 7 produce an adjacent format (marked \adj{} in Table~\ref{tab:method_matrix}).

\textit{Preprints and publication status.} Compared with larger topics such as image generation and language generation, SVG generation is a relatively smaller research area, and its newest systems often appear first as preprints. We therefore include preprints and record the publication status of every work as of October 2026. A work is \textsc{T1} if it has been accepted at or published in a peer-reviewed archival venue and \textsc{T2} if it is a preprint or a workshop paper. This gives 54 \textsc{T1} and 4 \textsc{T2} methods. Synthesis claims rest on \textsc{T1} evidence where possible, claims that rest only on \textsc{T2} evidence are labeled preliminary, and superiority claims are drawn only from comparisons among \textsc{T1} results.

\section{SVG Program Model and Correctness Criteria}
\label{sec:svg_program}

This section defines the object that every method in this survey produces and the criteria by which it is judged. Keeping the raw output string, the parsed program, its rendering, and the evaluation evidence apart prevents conflating properties from different stages of the pipeline \cite{svg11,svg2,quint03,fundamentalsComputerGraphics21,smoothVectorGraphicsSurvey22}.

\subsection{SVG Program Object}
\label{sec:program_object}

Let $c\in\mathcal C$ denote the condition: a text prompt, a raster image, an existing SVG with an instruction, or a structured specification. A generator does not emit a program directly. It emits a string, which may or may not be a well-formed SVG document. We therefore write $\Sigma^{*}$ for the set of strings over the output alphabet and $\mathcal V_{\mathrm{wf}}\subset\Sigma^{*}$ for the well-formed SVG programs, and we separate four objects:
\begin{equation}
\tilde v=G(c),\quad v=\mathrm{Parse}(\tilde v),\quad \hat I=R(v),\quad q=Q(\tilde v,c).
\label{eq:svg_program_object}
\end{equation}
Here $G:\mathcal C\to\Sigma^{*}$ is the generator, $\mathrm{Parse}:\Sigma^{*}\to\mathcal V_{\mathrm{wf}}\cup\{\bot\}$ returns a well-formed program or the failure symbol $\bot$, $R$ is a renderer defined only on $\mathcal V_{\mathrm{wf}}$, so $\hat I$ exists only when $v\neq\bot$, and $Q:\Sigma^{*}\times\mathcal C\to\mathcal E$ is the quality function. Because $Q$ takes the raw candidate as input and calls Parse and $R$ when a criterion needs the program or its rendering, a parse failure is a scored outcome and not an output that falls outside the model.
The evidence space $\mathcal E$ is heterogeneous by design, since $q$ may be a parser verdict, a similarity score, a path count, a human rating, or a task-specific check. The renderer is deterministic only after its environment is fixed, including the viewport, the supported features, style resolution, and fonts, and the same program can look different in a browser, a stand-alone viewer, or a partial toolchain \cite{svg11,svg2}. The task settings of Section~\ref{sec:tasks} instantiate Eq.~\eqref{eq:svg_program_object} differently. For text- and image-to-SVG, $c$ is a prompt or a raster image. For SVG-to-SVG, $c$ contains the source program and the instruction. For understanding and evaluation, the candidate is given and $q$ is the quantity of interest. When the output serves a particular domain, $c$ may also encode structured data or design specifications \cite{vectorfusion23,diffvg20,autofigureedit26,svgenius25,diagrambench25}.

The separation is needed because recent benchmarks and metrics evaluate properties that cannot be read off a rendering, including syntax validity, code compactness, structural modularity, human-aligned semantic quality, and relation accuracy \cite{svgenius25,SGPGenBench25,svgauge25,zhu2026structural,diagrambench25}. The same artifact also plays five roles in the literature. The \textit{source program} $v$ is an XML element tree with geometry, text, styling, grouping, and drawing order. The \textit{rendered view} $R(v)$ is the raster appearance produced by a renderer. The \textit{learning interface} holds the continuous coordinates and discrete tokens that a model reads and writes. The \textit{validation target} is the object that parsers, renderers, and structural checks inspect. The \textit{task-transformation object} is the input or output of text-to-SVG, image-to-SVG, editing, and scoring functions. A program can therefore look right and still be a poor SVG, because it may fail to parse in another renderer, contain redundant paths that hinder editing, or express diagram nodes and edges incorrectly \cite{svgenius25,SGPGenBench25,zhu2026structural,diagrambench25}.

\textit{Gradient access.} A standard rasterizer decides pixel coverage with a step function, so the rendered image is piecewise constant in the geometry and its gradient is zero almost everywhere. Differentiable rasterizers such as DiffVG replace the step with an antialiasing prefilter and obtain a smooth surrogate $\tilde R(\theta)$ whose gradient $\partial\tilde R/\partial\theta$ is informative for the continuous parameters $\theta$ of $v$, that is, control points, colors, stroke widths, and opacities \cite{diffvg20,liu2026bezier}.
This gradient exists for a fixed continuous parameterization, in which the number of elements, the command types, the drawing order, and the grouping stay constant while $\theta$ changes. Discrete structure is therefore not a variable of $\tilde R$ itself, but it can still be optimized indirectly. Relaxations replace a discrete choice with a continuous score, such as the path importance that Optimize \& Reduce uses to decide which paths to remove \cite{optreduce24}, and hybrid schemes alternate gradient steps with discrete edits, such as the layer-wise path addition of LIVE \cite{layerwise22}. Reinforcement learning and agentic repair act on discrete structure through rewards or explicit edits \cite{starvector_rl25,renderloop26,introsvg26}. In each case the gradient improves a proxy, and the structure changes only at the discrete steps. Much of the field's recent history follows from this boundary, since each later route was introduced to reach structure that gradient-based fitting reaches only indirectly.

\subsection{Structural Vocabulary}

The element tree described in Section~\ref{sec:svg_basics} affects more than the rendering. The element hierarchy decides which operations an authoring tool exposes, reuse affects file size and visual consistency, and a local attribute error can change the whole rendering through the cascade \cite{svg11,svg2,quint03,fundamentalsComputerGraphics21,smoothVectorGraphicsSurvey22,internsvg26,autofigureedit26}. Table~\ref{tab:svg_program_vocabulary} summarizes these structural views and what each implies for generation and evaluation. They reappear in the criteria below and in Section~\ref{sec:evaluation_failure}.

\begin{table}[t]
\centering
\caption{Structural views of the SVG program object and their implications for generation and evaluation.}
\label{tab:svg_program_vocabulary}
\footnotesize
\setlength{\tabcolsep}{3.0pt}
\renewcommand{\arraystretch}{1.03}
\begin{tabular}{@{}>{\raggedright\arraybackslash}p{0.23\columnwidth}>{\raggedright\arraybackslash}p{0.71\columnwidth}@{}}
\toprule
View & Generation and evaluation implication \\
\midrule
Source tree & Hierarchy defined by \texttt{<svg>}, \texttt{<g>}, \texttt{<defs>}, and \texttt{<use>} determines editability, reuse, and modularity \cite{svg11,svg2,quint03}. \\
Geometry and path & Shapes, path commands, and transforms encode layout. Their regularity affects fidelity, compactness, and stability under scaling \cite{fundamentalsComputerGraphics21,smoothVectorGraphicsSurvey22,diffvg20}. \\
Text, style, and reuse & Editable labels, paint properties, and shared definitions matter for diagrams, figures, and documents, and errors here can survive a plausible rendering \cite{diagrambench25,autofigureedit26,internsvg26}. \\
Rendering semantics & Viewport, cascade, drawing order, and feature support decide whether a parseable file produces visible, meaningful output \cite{svg11,svg2,svgenius25,svgauge25}. \\
Correctness evidence & Parsers, renderers, task checkers, human-aligned metrics, and structural diagnostics measure properties that image metrics miss \cite{svgenius25,SGPGenBench25,svgauge25,zhu2026structural}. \\
\bottomrule
\end{tabular}
\end{table}

\subsection{Four Correctness Criteria and Why Each Is Needed}
\label{sec:criteria}

The quality function $Q$ in Eq.~\eqref{eq:svg_program_object} is specialized into four criteria. Each one describes a different way in which the candidate of Fig.~\ref{fig:scenario} can fail, and each catches failures that the others miss.

\textbf{C1, syntax and renderability:} $\mathrm{Parse}(\tilde v)\neq\bot$ and $R(v)$ shows visible content under a specified renderer, viewport, and font set. A candidate that fails here has no value downstream, and parsing alone is not enough, because a well-formed file can still render blank when its elements are off-canvas or hidden, or when it refers to missing definitions \cite{svgenius25,svgen25}.

\textbf{C2, structural compactness and editability:} geometry, grouping, path regularity, and reuse are purposeful and maintainable. Two programs with the same rendering can differ greatly in size and in how easily they can be edited. On SVG-Bench, StarVector writes about 2.8k to 6.7k tokens per image, whereas tracing and optimization baselines such as AutoTrace, VTracer, and LIVE produce tens of thousands of path tokens \cite{starvector25}. If the three boxes are drawn as 140 fragments, a designer who wants to recolor one box has to find all of its fragments.

\textbf{C3, semantic and relational alignment:} the program expresses the objects, attributes, counts, labels, and relations that $c$ asks for. Global similarity can stay high while one relation is wrong, such as an arrow that skips a box, and benchmarks with programmatic checks find that counts, attribute binding, and spatial relations remain weak points of current models \cite{SGPGenBench25,diagrambench25}.

\textbf{C4, domain and workflow validity:} the program meets the requirements of its target workflow. The same SVG can serve as an icon and fail as a paper figure, for example because its labels are too small or its text has been converted to outlines that a co-author cannot edit \cite{autofigure26,autofigureedit26,vfig26}. Section~\ref{sec:domain_challenges} describes how C4 differs across domains.

The criteria form a dependency chain, because C2 to C4 can be assessed only for candidates that pass C1, and in most workflows C4 matters only once C3 holds.
The failure layers of Section~\ref{sec:svg_basics} map onto them directly, with syntax and rendering failures under C1, redundant geometry under C2, semantic errors under C3, and domain errors under C4.

\textit{Representation interfaces.} The criteria also explain why several representations coexist. A continuous interface exposes $\theta$ to gradient-based optimization, which makes C1 and visual fidelity easy to obtain but leaves C2 and the text and relation parts of C3 hard to express \cite{diffvg20,im2vec21}. A discrete interface serializes the program as tokens, so a model can emit text, groups, and reuse directly, which helps C2 and C3, but numbers become strings. A subword tokenizer may split a coordinate such as \texttt{123.4} into several tokens that carry no notion of numeric distance. The strings \texttt{3.4} and \texttt{34} can share tokens although their values differ by an order of magnitude, and a digit token means different things depending on its position in the number. One wrong token can therefore move a point far from its intended position, and the two endpoints of a path segment can lie many tokens apart, so nothing in the serialization keeps a path continuous or closed \cite{vhector25,ogezi2026tokens}. Longer context does not remove the problem, since vHector-3B models trained with 8k, 16k, and 32k contexts report DINO similarities of 37.76, 18.67, and 20.69 on the HeisenVec benchmark \cite{vhector25}. Multimodal interfaces expose code, rendering, and text together for generation and understanding \cite{unisvg25,internsvg26}. Raster feedback uses only $\hat I$, so it is most useful together with program-level checks \cite{svgenius25,svgauge25,SGPGenBench25}.

\section{Taxonomy: Four Classification Axes}
\label{sec:taxonomy}

To place each work without ambiguity, we organize the classification around four axes, each answering one question about a system, so that problem settings, application domains, and method families are kept apart (Table~\ref{tab:multi_axis_taxonomy}). An axis usually takes one value per system. A system that spans several tasks, or combines two mechanisms, feedback types, or domains, takes each of them, and Section~\ref{sec:axis_coverage} reports which combinations are sparse. Distinct from the four classification axes, the four correctness criteria specify the evidence by which outputs are judged and organize Sections~\ref{sec:data_benchmarks} and~\ref{sec:evaluation_failure}.

\begin{table*}[t]
\centering
\caption{The four classification axes, the scope label, and the correctness criteria. Each axis answers one question about a system. The Fig.~\ref{fig:scenario} column gives the stages of the running example at which each row applies, and the codes are used in Table~\ref{tab:method_matrix}. The criteria describe the evidence by which output is judged.}
\label{tab:multi_axis_taxonomy}
\footnotesize
\setlength{\tabcolsep}{3.6pt}
\renewcommand{\arraystretch}{1.04}
\begin{tabular}{@{}>{\raggedright\arraybackslash}p{0.09\textwidth}>{\raggedright\arraybackslash}p{0.19\textwidth}>{\raggedright\arraybackslash}p{0.5\textwidth}>{\raggedright\arraybackslash}p{0.06\textwidth}>{\raggedright\arraybackslash}p{0.09\textwidth}@{}}
\toprule
Axis & Question addressed & Values and codes & Fig.~\ref{fig:scenario} & Sections \\
\midrule
Task & What is the mapping from input to output? & text or specification to SVG (T), raster image to SVG (I), SVG to SVG by editing, completion, or animation of a given SVG (E), SVG to captions, answers, or scores (U) & 1, 6 & \ref{sec:tasks}, \ref{sec:axis_task}, \ref{sec:settings} \\
Mechanism & How is the candidate produced? & fitting $\theta$ to a target image through $\tilde R$ (Opt), optimizing or sampling under a CLIP, raster diffusion, or vector diffusion prior (Prior), decoding SVG commands or code tokens (Seq) & 3 & \ref{sec:axis_mech}, \ref{sec:base_mechanisms} \\
Feedback & What evidence returns to the generator, and when? & none, open loop (--), reward or preference optimization during training (RL), render, check, and revise at inference (Ver) & 8 & \ref{sec:axis_feedback}, \ref{sec:feedback_loops} \\
Domain & Where is the output used? & icons and illustrations (Ico), diagrams and scientific figures (Dia), documents, slides, and UI (Doc), typography (Typ), animation (Ani), general or mixed content (Gen) & 6, C4 & \ref{sec:axis_domain}, \ref{sec:domain_challenges} \\
\midrule
Scope label & Is the output SVG? & SVG-native, or adjacent format (\adj) such as TikZ, Lottie, diagram code, a raster illustration, or a scene program & 4 & \ref{sec:scope} \\
Criteria & Which property does a piece of evidence check? & C1 syntax and renderability, C2 compactness and editability, C3 semantic and relational alignment, C4 domain and workflow validity & 7 & \ref{sec:criteria}, \ref{sec:evaluation_failure} \\
\bottomrule
\end{tabular}
\end{table*}

\subsection{Task Axis}
\label{sec:axis_task}
The task axis records only the input and output of $G$ (Section~\ref{sec:tasks}), keeping application domains and benchmark construction separate from task definitions. A single domain such as diagrams is generated from text by DiagramAgent \cite{diagrambench25}, recovered from rasters by VFIG \cite{vfig26}, and edited in DiagramAgent's editing mode, whereas a benchmark evaluates one or more of the four tasks.
Each task value still carries its own evaluation pressure. Image-to-SVG emphasizes reconstruction, compact geometry, stable paths, and editable decomposition \cite{diffvg20,im2vec21,layerwise22,easyvec25,vfig26}. Text-to-SVG adds semantic alignment, syntax validity, coordinate stability, and source-level editability \cite{dreamfusion23,vectorfusion23,diffsketcher23,svgdreamer24,starvector25,omnisvg25,svgen25,vhector25,ogezi2026tokens}. SVG-to-SVG transformation starts from existing source, so its evaluation centers on locality, structural preservation, and renderability after the edit \cite{chat2svg25,wang2025robosvg}. Understanding and evaluation make the quality function itself the output \cite{svgenius25,SGPGenBench25,svgauge25,zhu2026structural}.

\subsection{Mechanism Axis}
\label{sec:axis_mech}
The mechanism axis records how a candidate is produced. In Opt, the parameters $\theta$ are fitted to a target image through a differentiable rasterizer, either per image or by a network trained with the same raster loss, as in Im2Vec and SuperSVG. In Prior, $\theta$ is optimized or sampled under a pretrained model, namely a raster prior such as CLIP, a raster diffusion model, or a diffusion model trained directly on vector data. In Seq, a learned decoder emits SVG commands or code tokens, in most systems one token at a time. A system may combine mechanisms, as Chat2SVG does when a language model drafts a template that diffusion guidance then refines \cite{chat2svg25}. What happens after a candidate is emitted is recorded separately on the feedback axis.
The mechanism also fixes which part of the program is modeled directly. Opt and Prior operate on the continuous parameters $\theta$ and express text, hierarchy, reuse, and relations only weakly, whereas Seq operates on the serialized code and inherits its long-context and numeric-token problems (Section~\ref{sec:criteria}) \cite{diffvg20,im2vec21,layerwise22,starvector25,omnisvg25,svgen25,vhector25,ogezi2026tokens}. Raster or latent intermediates bring in semantic priors, but because the signal is $R(v)$, they need program-level checks for syntax, grouping, and relations \cite{latentdiffusion22,dreamfusion23,vectorfusion23,svgdreamer24,svgenius25,SGPGenBench25}.

\subsection{Feedback Axis}
\label{sec:axis_feedback}
The feedback axis records what evidence returns to the generator after a candidate exists, and when. An open-loop system produces a candidate in one pass and is evaluated afterwards. In RL, rendered or parsed candidates are scored during training and the scores update the model. In Ver, the system renders or checks its candidate at inference and revises it before returning. Optimization already renders at every step, but that loop is the mechanism itself and compares against a fixed target, so the feedback axis records only evidence beyond the generation objective, such as a reward model, a parser, or a verifier. The two axes are independent in practice. RLRF adds a training-time reward to a sequence model \cite{starvector_rl25}, DeTikZify adds inference-time search to autoregressive decoding \cite{detikzify24}, and VFIG adds a training-time reward to figure recovery \cite{vfig26}.

\subsection{Domain Axis and Scope Label}
\label{sec:axis_domain}
The domain axis records where the output will be used. Icons and illustrations, diagrams and scientific figures, documents and interfaces, typography, and animation place different demands on C4, which Section~\ref{sec:domain_challenges} details. Systems that target several kinds of content are labeled general. Separately from the four axes, every system carries the scope label of Section~\ref{sec:scope}, which records whether its output is SVG or an adjacent format.
Metrics and domain requirements are tied to a task and a domain \cite{diagrambench25,autofigure26,layoutGenerationSurvey23,vanim26}.

\subsection{Coverage of the Axes in the Literature}
\label{sec:axis_coverage}
\begin{figure*}[t]
\centering
\includegraphics[width=\textwidth]{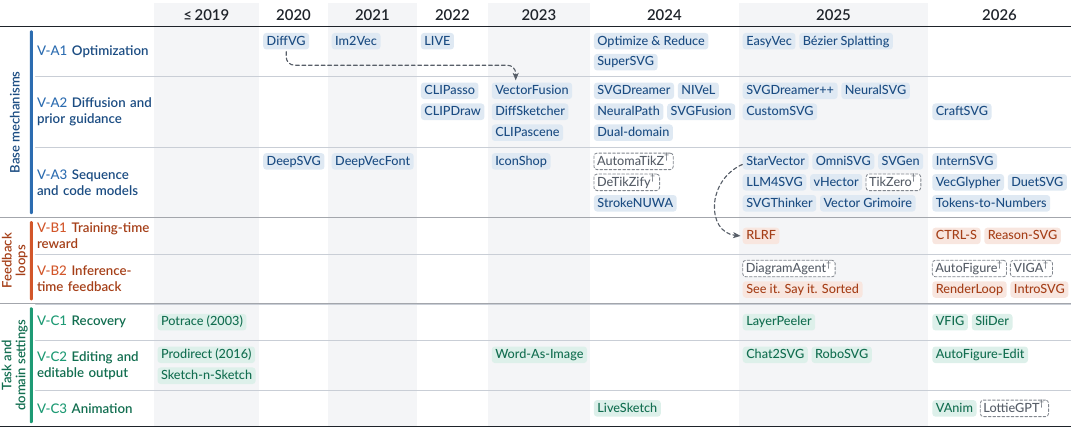}
\caption{Method families and timeline. Rows follow the organization of Section~\ref{sec:methods} (three base mechanisms, two feedback loops, and three task and domain settings), and columns give the publication year. Each of the 58 methods of Table~\ref{tab:method_matrix} appears once, in the row where it is mainly discussed, and the $\le$2019 column adds three foundational works that are not counted among them. Dashed boxes with \adj{} mark adjacent output formats. Dashed arrows indicate two lineages: differentiable rendering enabled score-distillation methods, and rendering rewards were later added to code models.}
\label{fig:timeline}
\end{figure*}

Table~\ref{tab:method_matrix} classifies all 58 methods, and Fig.~\ref{fig:timeline} arranges them by year and by the part of Section~\ref{sec:methods} in which they are discussed. In Table~\ref{tab:method_matrix}, a system with two values on an axis is counted under each. First, sequence decoding has become the dominant mechanism. Sequence models account for 3 of the 12 methods from 2020 to 2023 and for 28 of the 35 methods from 2025 and 2026, whereas prior guidance accounts for 16 of the 21 methods whose domain is icons and illustrations. Second, closed-loop feedback is recent, since all 14 methods with RL or Ver appeared in 2024 or later, 9 of them in 2026. Third, several values and combinations rest on few methods. Nine of the eleven SVG-to-SVG methods are sequence models, and the other two only move the control points of given paths under a diffusion prior, so only sequence models add, remove, or regroup the elements of a given program. Understanding outputs (2 methods), documents (2), and typography (3) are sparsely covered, and five of the eight diagram and figure methods produce an adjacent format, so SVG-native evidence for relation-heavy graphics remains thin.
The counts are consistent with two broader trends. Verification is moving into the generation loop \cite{starvector_rl25,renderloop26,introsvg26,reasonsvg25}, and attention is shifting from icons to diagrams, figures, documents, and animation \cite{diagrambench25,autofigure26,internsvg26,vanim26}.

\begin{table*}[t]
\centering
\caption{Classification of all 58 reviewed methods on the four axes of Table~\ref{tab:multi_axis_taxonomy}, grouped by the subsection of Section~\ref{sec:methods} in which they are discussed. Task: T text or specification, I raster image, E SVG-to-SVG, U understanding. Mechanism: Opt reconstruction optimization, Prior prior guidance or diffusion, Seq sequence or code decoding. Feedback: -- open loop, RL training-time reward, Ver inference-time verification. Domain: Ico icons and illustrations, Dia diagrams and figures, Doc documents and UI, Typ typography, Ani animation, Gen general. Status (October 2026): T1 accepted at or published in a peer-reviewed archival venue, T2 preprint or workshop paper. \adj{} adjacent output format.}
\label{tab:method_matrix}
\scriptsize
\setlength{\tabcolsep}{2.2pt}
\renewcommand{\arraystretch}{0.98}
\begin{minipage}[t]{0.495\textwidth}
\begin{tabular}{@{}>{\raggedright\arraybackslash}p{0.34\linewidth}>{}c>{}c>{\raggedright\arraybackslash}p{0.12\linewidth}>{\raggedright\arraybackslash}p{0.11\linewidth}>{\raggedright\arraybackslash}p{0.08\linewidth}>{}l@{}}
\toprule
Method & Year & Status & Task & Mech. & Loop & Domain \\
\midrule
\multicolumn{7}{@{}>{}l}{\textit{V-A1 Reconstruction optimization}} \\
DiffVG~\cite{diffvg20} & 2020 & T1 & I & Opt & -- & Gen \\
Im2Vec~\cite{im2vec21} & 2021 & T1 & I & Opt & -- & Ico \\
LIVE~\cite{layerwise22} & 2022 & T1 & I & Opt & -- & Gen \\
Optimize \& Reduce~\cite{optreduce24} & 2024 & T1 & I & Opt & -- & Gen \\
SuperSVG~\cite{supersvg24} & 2024 & T1 & I & Opt & -- & Gen \\
EasyVec~\cite{easyvec25} & 2025 & T1 & I & Opt & -- & Gen \\
B\'ezier Splatting~\cite{liu2026bezier} & 2025 & T1 & I & Opt & -- & Gen \\
\multicolumn{7}{@{}>{}l}{\textit{V-A2 Diffusion and prior guidance}} \\
CLIPasso~\cite{clipasso22} & 2022 & T1 & I & Prior & -- & Ico \\
CLIPDraw~\cite{clipdraw21} & 2022 & T1 & T & Prior & -- & Ico \\
CLIPascene~\cite{clipascene22} & 2023 & T1 & I & Prior & -- & Ico \\
VectorFusion~\cite{vectorfusion23} & 2023 & T1 & T & Prior & -- & Ico \\
DiffSketcher~\cite{diffsketcher23} & 2023 & T1 & T & Prior & -- & Ico \\
SVGDreamer~\cite{svgdreamer24} & 2024 & T1 & T & Prior & -- & Ico \\
NIVeL~\cite{nivel24} & 2024 & T1 & T & Prior & -- & Ico \\
NeuralPath~\cite{neuralpath24} & 2024 & T1 & T & Prior & -- & Ico \\
Dual-domain~\cite{dualdiff24} & 2024 & T1 & T & Prior & -- & Ico \\
SVGFusion~\cite{xing2024svgfusion} & 2024 & T2 & T & Prior & -- & Ico \\
SVGDreamer++~\cite{svgdreamer2_25} & 2025 & T1 & T & Prior & -- & Ico \\
NeuralSVG~\cite{neuralsvg25} & 2025 & T1 & T & Prior & -- & Ico \\
CustomSVG~\cite{customsvg25} & 2025 & T1 & T & Prior & -- & Ico \\
CraftSVG~\cite{craftsvg24} & 2026 & T1 & T & Prior & -- & Ico \\
\multicolumn{7}{@{}>{}l}{\textit{V-A3 Sequence and code models}} \\
DeepSVG~\cite{deepsvg20} & 2020 & T1 & E & Seq & -- & Ico \\
DeepVecFont~\cite{deepvecfont21} & 2021 & T1 & I,E & Seq,Opt & -- & Typ \\
IconShop~\cite{iconshop23} & 2023 & T1 & T & Seq & -- & Ico \\
AutomaTikZ\adj~\cite{automatikz24} & 2024 & T1 & T & Seq & -- & Dia \\
DeTikZify\adj~\cite{detikzify24} & 2024 & T1 & I & Seq & Ver & Dia \\
StrokeNUWA~\cite{strokenuwa24} & 2024 & T1 & T & Seq & -- & Ico \\
Vector Grimoire~\cite{pmlr-v267-cipriano25a} & 2025 & T1 & T & Seq & -- & Ico \\
StarVector~\cite{starvector25} & 2025 & T1 & T,I & Seq & -- & Gen \\
OmniSVG~\cite{omnisvg25} & 2025 & T1 & T,I & Seq & -- & Gen \\
\bottomrule
\end{tabular}
\end{minipage}\hfill
\begin{minipage}[t]{0.495\textwidth}
\begin{tabular}{@{}>{\raggedright\arraybackslash}p{0.34\linewidth}>{}c>{}c>{\raggedright\arraybackslash}p{0.12\linewidth}>{\raggedright\arraybackslash}p{0.11\linewidth}>{\raggedright\arraybackslash}p{0.08\linewidth}>{}l@{}}
\toprule
Method & Year & Status & Task & Mech. & Loop & Domain \\
\midrule
\multicolumn{7}{@{}>{}l}{\textit{V-A3 Sequence and code models (continued)}} \\
LLM4SVG~\cite{empowering24} & 2025 & T1 & T,U & Seq & -- & Gen \\
SVGen~\cite{svgen25} & 2025 & T1 & T & Seq & RL & Gen \\
SVGThinker~\cite{svgthinker25} & 2025 & T1 & T & Seq & -- & Gen \\
vHector~\cite{vhector25} & 2025 & T1 & T & Seq & -- & Gen \\
TikZero\adj~\cite{tikzero25} & 2025 & T1 & T & Seq & -- & Dia \\
InternSVG~\cite{internsvg26} & 2026 & T1 & T,I,E,U & Seq & -- & Gen,Ani \\
VecGlypher~\cite{vecglypher26} & 2026 & T1 & T & Seq & -- & Typ \\
DuetSVG~\cite{duetsvg25} & 2026 & T1 & T,I & Seq & -- & Gen \\
Tokens-to-Numbers~\cite{ogezi2026tokens} & 2026 & T2 & T & Seq & -- & Gen \\
\multicolumn{7}{@{}>{}l}{\textit{V-B1 Training-time reward}} \\
RLRF~\cite{starvector_rl25} & 2025 & T1 & I,T & Seq & RL & Gen \\
Reason-SVG~\cite{reasonsvg25} & 2026 & T1 & T & Seq & RL & Gen \\
CTRL-S~\cite{ctrls26} & 2026 & T1 & T,I,E & Seq & RL & Gen \\
\multicolumn{7}{@{}>{}l}{\textit{V-B2 Inference-time feedback}} \\
DiagramAgent\adj~\cite{diagrambench25} & 2025 & T1 & T,I,E & Seq & Ver & Dia \\
See it. Say it. Sorted~\cite{zhang2025see} & 2025 & T2 & T & Seq & Ver & Dia \\
AutoFigure\adj~\cite{autofigure26} & 2026 & T1 & T & Seq & Ver & Dia \\
VIGA\adj~\cite{viga26} & 2026 & T1 & I,E & Seq & Ver & Doc \\
RenderLoop~\cite{renderloop26} & 2026 & T1 & T,I & Seq & Ver & Gen \\
IntroSVG~\cite{introsvg26} & 2026 & T1 & T & Seq & RL,Ver & Gen \\
\multicolumn{7}{@{}>{}l}{\textit{V-C1 Recovery}} \\
LayerPeeler~\cite{layerpeeler25} & 2025 & T1 & I & Prior & -- & Ico \\
SliDer~\cite{slider25} & 2026 & T1 & I & Seq & Ver & Doc \\
VFIG~\cite{vfig26} & 2026 & T1 & I & Seq & RL & Dia \\
\multicolumn{7}{@{}>{}l}{\textit{V-C2 Editing and editable output}} \\
Word-As-Image~\cite{wordasimage23} & 2023 & T1 & E & Prior & -- & Typ \\
Chat2SVG~\cite{chat2svg25} & 2025 & T1 & T,E & Seq,Prior & -- & Ico \\
RoboSVG~\cite{wang2025robosvg} & 2025 & T2 & T,I,E & Seq & -- & Gen \\
AutoFigure-Edit~\cite{autofigureedit26} & 2026 & T1 & T & Seq,Prior & -- & Dia \\
\multicolumn{7}{@{}>{}l}{\textit{V-C3 Animation}} \\
LiveSketch~\cite{livesketch24} & 2024 & T1 & E & Prior & -- & Ani \\
VAnim~\cite{vanim26} & 2026 & T1 & E & Seq & RL & Ani \\
LottieGPT\adj~\cite{lottiegpt26} & 2026 & T1 & T,I & Seq & -- & Ani \\
\bottomrule
\end{tabular}
\end{minipage}
\end{table*}

\section{SVG Generation and Editing Methods}
\label{sec:methods}

This section reviews the methods of Table~\ref{tab:method_matrix} in three parts that follow the axes of Section~\ref{sec:taxonomy}. Section~\ref{sec:base_mechanisms} covers the three base mechanisms, Section~\ref{sec:feedback_loops} covers the two feedback loops that can wrap around them, and Section~\ref{sec:settings} covers recovery, editing, and animation, three settings in which the mechanisms meet additional constraints. Each family is discussed through its setting, core idea, representative systems, strengths, limitations, and evaluation gaps, and Section~\ref{sec:methods_synthesis} gives the cross-paper conclusions. We return to the diagram request of Fig.~\ref{fig:scenario} to show what each family does with it. The families are not mutually exclusive, since one pipeline can combine several of them. The routing from tasks to mechanisms is also uneven. In Table~\ref{tab:method_matrix}, image-to-SVG and SVG-to-SVG are each served by all three mechanisms, and text-to-SVG is divided between prior guidance and sequence models. Relation-heavy assets lean on feedback loops, and animation adds temporal constraints to the same program interfaces. For each family, the question is which criteria it can optimize directly and which it leaves to checking, repair, or downstream editing.

\subsection{Base Generation Mechanisms}
\label{sec:base_mechanisms}

\subsubsection{Reconstruction Optimization}
\label{sec:opt}

\begin{figure}[t]
\centering
\includegraphics[width=\linewidth]{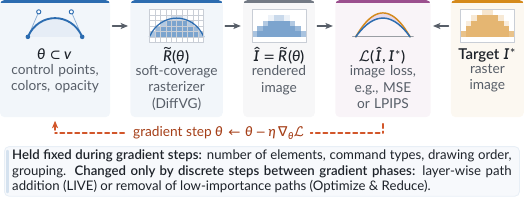}
\caption{Reconstruction optimization. The continuous parameters $\theta$ are rendered by a differentiable rasterizer and fitted to a target image by gradient descent. The number of elements, the command types, the drawing order, and the grouping are fixed during the gradient steps and change only through discrete steps between gradient phases.}
\label{fig:paradigm_geomopt}
\end{figure}

Optimization methods start from a target raster $I^\ast$, which suits them to image-to-SVG reconstruction (Fig.~\ref{fig:paradigm_geomopt}). They solve
\begin{equation}
\theta^\ast=\arg\min_{\theta}\ \mathcal L\big(\tilde R(\theta),\,I^\ast\big)
\label{eq:opt}
\end{equation}
with an image loss such as MSE or LPIPS. DiffVG introduced the differentiable rasterizer that makes Eq.~\eqref{eq:opt} tractable \cite{diffvg20}, and Im2Vec trains a generator of closed B\'ezier paths with raster supervision only \cite{im2vec21}. LIVE adds paths layer by layer to obtain a layered and more editable decomposition \cite{layerwise22}, EasyVec targets editable multi-layer, multi-scale vectorization \cite{easyvec25}, Optimize \& Reduce removes paths of low importance to reach a compact result \cite{optreduce24}, and B\'ezier Splatting speeds up the differentiable rasterizer used for such fitting \cite{liu2026bezier}. SuperSVG instead trains networks to predict superpixel paths in a coarse stage and a refinement stage, and it takes about one second for 4,000 paths, whereas LIVE takes about six GPU hours for 500 \cite{supersvg24}. Given a rendered picture of the diagram in Fig.~\ref{fig:scenario}, these methods reproduce it closely, but the boxes and labels are reconstructed as paths whose number and grouping depend on initialization and on the outer structural steps. Their limitation is the gradient boundary of Section~\ref{sec:program_object}. Under a fixed continuous parameterization, the gradient leaves the number of paths, topology, grouping, and text untouched. The layer-wise and reduction steps that change this structure act through proxies such as path importance. Evaluations in this family report reconstruction fidelity far more often than editability or hierarchy, which element-level diagnostics such as SVGloo are designed to expose \cite{zhu2026structural}.

\subsubsection{Diffusion and Prior Guidance}
\label{sec:prior}

\begin{figure}[t]
\centering
\includegraphics[width=\linewidth]{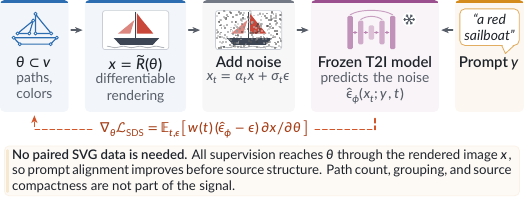}
\caption{Score distillation. The rendering $x=\tilde R(\theta)$ is noised and scored by a frozen text-to-image diffusion model, and the SDS gradient of Eq.~\eqref{eq:sds} updates $\theta$. Supervision reaches the program only through its rendering.}
\label{fig:paradigm_sds}
\end{figure}

Prior-guided methods address text-to-SVG generation without paired text-SVG data by borrowing the knowledge of a pretrained raster model. CLIPDraw optimized strokes to maximize CLIP similarity with a prompt \cite{clipdraw21}, and CLIPasso and CLIPascene used CLIP-based losses to turn images into abstract sketches \cite{clipasso22,clipascene22}. VectorFusion and DiffSketcher replaced CLIP with score distillation sampling (SDS) from a text-to-image diffusion model \cite{vectorfusion23,diffsketcher23,dreamfusion23} (Fig.~\ref{fig:paradigm_sds}). With $x=\tilde R(\theta)$, SDS uses the gradient
\begin{equation}
\nabla_\theta\mathcal L_{\mathrm{SDS}}=\mathbb E_{t,\epsilon}\Big[w(t)\big(\hat\epsilon_\phi(x_t;y,t)-\epsilon\big)\frac{\partial x}{\partial\theta}\Big],
\label{eq:sds}
\end{equation}
where $x_t=\alpha_t x+\sigma_t\epsilon$ is the rendering noised to timestep $t$ with Gaussian noise $\epsilon$, $\hat\epsilon_\phi$ is the frozen denoiser conditioned on the prompt $y$, and $w(t)$ is a weighting \cite{dreamfusion23}. Classifier-free guidance and score-based formulations carry over from raster diffusion \cite{cfg22,sde21}, as do the text-conditioning interfaces of raster generators \cite{glide22,imagen22,dalle2_22,vqganclip22,textdiffuser23}. Because Eq.~\eqref{eq:sds} acts only through the rendered image, these methods improve prompt alignment before they improve source structure, and later work adds structure in three ways. SVGDreamer and SVGDreamer++ decompose the scene into foreground and background objects with attention maps and diversify results with particle-based score distillation \cite{svgdreamer24,svgdreamer2_25}. NIVeL, NeuralPath, and NeuralSVG change the parameterization to implicit layers, learned path representations, and an implicit network for the whole SVG \cite{nivel24,neuralpath24,neuralsvg25}. Dual-domain diffusion and SVGFusion train diffusion models in a vector or vector-latent space \cite{dualdiff24,xing2024svgfusion}. CustomSVG and CraftSVG add two further controls, path-level style separation and layout planning before guidance \cite{customsvg25,craftsvg24}. For the diagram request, SDS can produce a picture that reads as three boxes and two arrows, but the labels are drawn as shapes and the number of paths is fixed by the user in advance. The family covers open-vocabulary prompts without captioned SVG corpora, which makes it most useful when semantic coverage matters more than structural reuse. Per-sample optimization is slow, and the source structure is constrained only indirectly. Few evaluations report path counts or parser checks for its outputs \cite{vectorfusion23,svgdreamer24,svgenius25,SGPGenBench25}.

\subsubsection{Sequence and Code Models}
\label{sec:seq}

\begin{figure}[t]
\centering
\includegraphics[width=\linewidth]{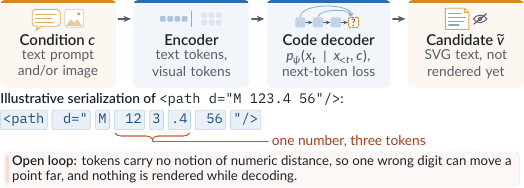}
\caption{Sequence and code models. A decoder writes the SVG as tokens conditioned on text or image features (Eq.~\eqref{eq:ar}). In the illustrative tokenization below, one coordinate is split into several tokens, and nothing is rendered during decoding.}
\label{fig:paradigm_arcode}
\end{figure}

Sequence models generate the program itself (Fig.~\ref{fig:paradigm_arcode}). A decoder with parameters $\psi$ factorizes the candidate into tokens $x_1,\dots,x_T$,
\begin{equation}
p_\psi(\tilde v\mid c)=\prod_{t=1}^{T}p_\psi(x_t\mid x_{<t},c),
\label{eq:ar}
\end{equation}
and is trained with next-token cross-entropy on paired data. DeepSVG learned a hierarchical latent space of icons with a non-autoregressive decoder \cite{deepsvg20}, DeepVecFont generates the glyphs of a font from a few reference glyphs, given as images and command sequences, and refines the decoded outlines with a differentiable rasterizer \cite{deepvecfont21}, and IconShop introduced text-conditioned autoregressive icon generation over tokenized path commands \cite{iconshop23}. Current systems differ in three design choices. First, in the output vocabulary, StarVector, built on a code language model, writes raw SVG with its full set of primitives \cite{starvector25}, OmniSVG parameterizes commands and coordinates as dedicated tokens \cite{omnisvg25}, Vector Grimoire decodes from a learned codebook of shapes \cite{pmlr-v267-cipriano25a}, StrokeNUWA has a language model predict vector-quantized stroke tokens that a separate decoder turns back into paths \cite{strokenuwa24}, and Tokens-to-Numbers predicts coordinates as continuous values instead of digit strings \cite{ogezi2026tokens}. Second, in supervision, LLM4SVG adds SVG-specific instruction tuning for generation and understanding \cite{empowering24}, SVGen combines a corpus of one million samples with curriculum learning, chain-of-thought annotations, and reinforcement learning \cite{svgen25}, and SVGThinker trains on the step-by-step rendering of primitives \cite{svgthinker25}. Third, in scale and coverage, vHector studies long-context generation on the HeisenVec corpus \cite{vhector25}, DuetSVG adds internal visual guidance to unified multimodal generation \cite{duetsvg25}, InternSVG handles generation, editing, understanding, and animation in one model \cite{internsvg26}, and VecGlypher applies the approach to glyphs \cite{vecglypher26}. More recently, Qwen-SVG covers images, multilingual text, animation, and audio within a single code document \cite{zhang2026qwensvgunifiedvisionlanguageaudiogeneration}. TikZ systems follow the same recipe with another output language \cite{automatikz24,detikzify24,tikzero25}, and the VCode benchmark uses SVG as a symbolic visual representation for multimodal coding, making the program a target of understanding as well as generation \cite{lin2025vcode}. For the diagram request, a code model can write three \texttt{<rect>} elements, three \texttt{<text>} labels, and two arrows directly, which gives the compact and editable result that the previous families struggle to reach. Nothing is rendered during decoding (Fig.~\ref{fig:paradigm_arcode}), so a dropped closing tag or a mistyped coordinate is found only afterwards. The family gives direct access to the full SVG vocabulary, including text, groups, gradients, and reuse. It is fragile in long, coordinate-dense layouts, where local token errors grow into global geometric failure (Section~\ref{sec:criteria}). Reported evaluations still show failures in dense multi-element layouts and labeled diagrams \cite{starvector25,svgenius25,internsvg26}.

\subsection{Feedback Loops}
\label{sec:feedback_loops}

\subsubsection{Training-Time Reward}
\label{sec:rl}

\begin{figure}[t]
\centering
\includegraphics[width=\linewidth]{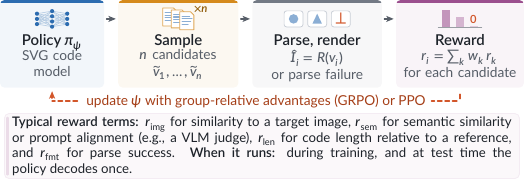}
\caption{Training-time reward. Sampled candidates are parsed, rendered, and scored, and the rewards update the policy (Eq.~\eqref{eq:rl}). The loop runs only during training.}
\label{fig:paradigm_rl}
\end{figure}

Training-time feedback closes the open loop of sequence models by rendering sampled candidates and turning the result into a reward (Fig.~\ref{fig:paradigm_rl}). With a reward $r(\tilde v,c)$, the model is fine-tuned to maximize
\begin{equation}
J(\psi)=\mathbb E_{c}\,\mathbb E_{\tilde v\sim\pi_\psi(\cdot\mid c)}\big[r(\tilde v,c)\big]
\label{eq:rl}
\end{equation}
with policy-gradient methods \cite{williams1992simple,ppo17} or with group-relative policy optimization (GRPO), in which each candidate's reward is compared with the mean reward of its sampled group \cite{starvector_rl25}. RLRF post-trains SVG code models with rewards for image similarity, semantic similarity, and code length on image-to-SVG reconstruction, and applies the same idea to text-to-SVG with a vision-language judge \cite{starvector_rl25}. Reason-SVG rewards intermediate drawing rationales together with renderability and visual quality \cite{reasonsvg25}, CTRL-S trains one model for text-to-SVG, image-to-SVG, and code repair with several rewards \cite{ctrls26}, and preference-based reward design follows earlier work on learning from human preferences \cite{drlhp17}. VFIG and VAnim use training-time rewards for figure recovery and animation (Section~\ref{sec:settings}), and the human-authored VectorGym benchmark trains a baseline with RLRF-style rendering rewards \cite{rodriguez-etal-2026-vectorgym}. For the diagram request, a reward that includes parse success and code length pushes the model away from unclosed tags and fragmented paths, whereas a wrong arrow is penalized only if some reward term checks relations. Verification thus moves into training while inference remains a single pass. Rendering the samples also exposes silent failures, such as blank or off-canvas renderings, that an open-loop decoder would leave unnoticed. A reward that omits a property gives the policy no reason to keep it. A misaligned critic or validator creates new failure modes, and training requires many rendered rollouts. Many papers report better outcomes after adding feedback, but few measure the contribution of each reward term, the sensitivity to reward weights, or the cases in which the reward itself is wrong \cite{starvector_rl25,reasonsvg25,ctrls26}. The approach is most convincing when the relevant source errors can be detected automatically during training.

\subsubsection{Inference-Time Feedback}
\label{sec:agentic}

\begin{figure}[t]
\centering
\includegraphics[width=\linewidth]{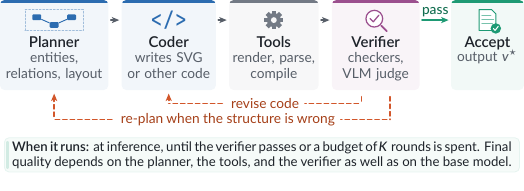}
\caption{Inference-time feedback in an agentic pipeline. A planner, a coder, tools, and a verifier revise the candidate (Eq.~\eqref{eq:revise}) until the verifier accepts it or the budget of $K$ rounds is spent.}
\label{fig:paradigm_agentic}
\end{figure}

Inference-time feedback renders or checks a candidate before returning it and revises the candidate when a check fails (Fig.~\ref{fig:paradigm_agentic}). The loop
\begin{equation}
\tilde v^{(k+1)}=\mathrm{Revise}\big(\tilde v^{(k)},\,Q(\tilde v^{(k)},c)\big),\qquad k=0,\dots,K-1,
\label{eq:revise}
\end{equation}
stops when the verifier accepts or the budget $K$ is spent. Systems differ in who revises and what is checked. In agentic pipelines, separate roles plan, write code, call tools, and verify. DiagramAgent uses planning, coding, diagram-to-code, and checking agents for diagram generation, coding, and editing, with compiler feedback and model-based checks \cite{diagrambench25}. \textit{See it.\ Say it.\ Sorted} composes diagrams with a multi-agent loop \cite{zhang2025see}. AutoFigure plans a symbolic SVG or HTML layout from long scientific text, refines it in a critique loop, renders the final illustration as an image, and then checks the rendered labels with OCR against the layout and overlays corrected vector text \cite{autofigure26}. On FigureBench, which contains 3,300 long-form text-figure pairs, AutoFigure obtains the best overall scores among the compared systems, and in an expert study it wins 83.3\% of comparisons against figures from other AI systems \cite{autofigure26}. VIGA applies a write, run, render, compare, and revise loop to Blender and slide programs \cite{viga26}. Other systems keep the loop inside one model. RenderLoop inserts the rendered canvas into the decoding context after each code fragment \cite{renderloop26}, IntroSVG trains one model to act as generator and critic and repairs drafts with its own critique \cite{introsvg26}, and DeTikZify searches TikZ programs with Monte Carlo tree search guided by rendering similarity \cite{detikzify24}. General agent frameworks such as ReAct, Toolformer, MetaGPT, and AutoGen supply the tool-calling template \cite{react23,toolformer23,metagpt24,wu2024autogen}, although SVG generation demands stricter structural validity than generic agent benchmarks usually check. For the diagram request, a verifier that parses the file and checks which boxes each arrow connects catches both the missing closing tag and the wrong arrow of Fig.~\ref{fig:scenario}, which makes this family a direct way to enforce C3 and check C4 in relation-heavy graphics, provided the verifier checks relations explicitly. It suits diagrams, scientific figures, and document-like assets, where layout logic and label correctness matter as much as appearance. Output quality depends on the planner, the tools, retrieval coverage, and the verifier as much as on the base model. Latency grows with $K$, and most papers report final results without separating these contributions or measuring how often the verifier misses an error \cite{diagrambench25,autofigure26,viga26}. A fair comparison with single-pass generators needs experiments that separate the gains from orchestration, from stronger base models, and from narrower task definitions.

\subsection{Task and Domain Settings}
\label{sec:settings}

The three settings below are not mechanisms, but task or domain values in which the mechanisms of Sections~\ref{sec:base_mechanisms} and~\ref{sec:feedback_loops} meet constraints that generic generation does not impose.

\subsubsection{Raster, Figure, and Document Recovery}
\label{sec:recovery}

Recovery methods convert a raster image into an SVG that keeps the structure of the original, including its layers, text, and relations, and their outputs range from flat tracings to semantically typed hierarchies. Potrace is the classic tracing baseline and recovers contours without semantics \cite{potrace03}. LayerPeeler builds a layer graph with a vision-language model, removes the topmost layer, inpaints what it covered with a diffusion model, and repeats, so that occluded objects are recovered as complete shapes \cite{layerpeeler25}. SliDer recovers slides as compact SVG with text kept as text through vision-language detection and iterative refinement \cite{slider25}, VFIG vectorizes complex scientific figures with rubric-based reinforcement learning \cite{vfig26}, and InternSVG connects image-conditioned generation with editing and understanding in one model \cite{internsvg26}. Qwen-SVG produces a semantically typed hierarchy directly from a photograph, with named groups for objects and their parts \cite{zhang2026qwensvgunifiedvisionlanguageaudiogeneration}. Chart and figure datasets and GUI-to-code work indicate which semantics such recovery should preserve \cite{figureqa18,plotqa20,chartqa22,scicap21,pix2code18}. The main difficulty is that pixel fidelity does not imply a useful program, because the diagram of Fig.~\ref{fig:scenario}, recovered from a screenshot, can match the pixels while its labels are recovered as outlines and its arrows as paths attached to no box. No shared protocol yet measures editable recovery, and current evaluations are specific to each paper \cite{vfig26,slider25,zhu2026structural}.

\subsubsection{Editing and Editable Output}
\label{sec:editing}

Editing methods take an SVG and an instruction and return a revised SVG, and their correctness condition is locality, meaning that the requested change happens and nothing else changes. Chat2SVG drafts SVG with a language model, refines detail with image diffusion guidance, and supports instruction-based modification \cite{chat2svg25}. RoboSVG generates from partial SVGs or images and supports interactive refinement \cite{wang2025robosvg}, and InternSVG, CTRL-S, and DiagramAgent include editing or repair as one task among several \cite{internsvg26,ctrls26,diagrambench25}. Word-As-Image deforms the outline of a given letter toward a semantic concept with score distillation and keeps the letter legible with an as-conformal-as-possible loss on its control points and a tone loss on its rendering \cite{wordasimage23}. For style-conditioned control, CustomSVG separates path-level content from a reference style distilled from a customized image diffusion model \cite{customsvg25}. AutoFigure-Edit addresses editability from the output side. It generates scientific illustrations from long text and a style reference as structured SVG with an embedded editor, so that later changes do not require regeneration \cite{autofigureedit26}. Bidirectional programming systems such as Prodirect Manipulation and Sketch-n-Sketch showed earlier how edits on a rendered view can be mapped back to source code \cite{prodirect16,sketchnsketch19}. For the diagram of Fig.~\ref{fig:scenario}, an edit that recolors Model can leave the file parsing and rendering correctly while it also moves Data or detaches an arrow. As Section~\ref{sec:axis_coverage} notes, nine of the eleven SVG-to-SVG methods are sequence models, and the other two, Word-As-Image and LiveSketch, only move the control points of given paths \cite{wordasimage23,livesketch24}. Few benchmarks measure locality directly \cite{svgenius25,rodriguez-etal-2026-vectorgym,zhu2026structural}.

\subsubsection{Animation}
\label{sec:animation}

Animation extends the program in time, so correctness includes stable object identity, coherent motion, and editable keyframes in addition to per-frame quality. LiveSketch animates a given vector sketch by predicting per-frame displacements of its control points and a global affine transform, optimized with score distillation from a text-to-video diffusion model \cite{livesketch24}. VAnim keeps a persistent SVG tree and predicts sparse state updates on it, trained by reinforcement learning with rendering feedback \cite{vanim26}. LottieGPT tokenizes Lottie animations, a JSON-based vector animation format, for autoregressive generation \cite{lottiegpt26}, and InternSVG treats animation as one of its tasks \cite{internsvg26}. Whereas LiveSketch and VAnim animate a graphic that is given, Qwen-SVG also generates the scene itself, animating its SVG groups with CSS keyframes from a text prompt, a still image, or a reference video \cite{zhang2026qwensvgunifiedvisionlanguageaudiogeneration}. If the diagram of Fig.~\ref{fig:scenario} is animated, frame-wise image similarity says little about whether each box keeps its identity across frames. Current evaluations still emphasize per-frame quality over motion coherence, and no shared benchmark yet measures editable keyframe recovery, object identity, or motion consistency under retiming and revision \cite{vanim26,lottiegpt26,internsvg26}.

\subsection{What Has Worked, What Has Not, and Why}
\label{sec:methods_synthesis}

The family reviews support seven cross-paper propositions. They summarize the reported evidence in the corpus, and claims that rest only on \textsc{T2} evidence are marked as preliminary.

\textbf{S1. Differentiable rendering improves reconstruction fidelity, not source regularity.} Under a fixed continuous parameterization, image losses fit geometry well, while path count, topology, and grouping change only through discrete outer steps whose effect is rarely evaluated \cite{diffvg20,im2vec21,layerwise22,optreduce24,easyvec25}.

\textbf{S2. Score distillation gains semantic coverage at the expense of source structure.} Prior guidance reaches open-vocabulary prompts without SVG corpora, but because supervision passes through the rendering, structure is constrained only indirectly. Vector-native diffusion and implicit parameterizations narrow this gap without closing it \cite{vectorfusion23,svgdreamer24,svgdreamer2_25,nivel24,neuralsvg25,dualdiff24,xing2024svgfusion}.

\textbf{S3. Code models widen the structural vocabulary and expose numeric fragility.} Sequence models emit text, groups, gradients, and reuse directly \cite{starvector25,omnisvg25,svgen25,empowering24,internsvg26}, but coordinate serialization degrades with sequence length \cite{vhector25}. Continuous-number decoding is promising but preliminary \cite{ogezi2026tokens}.

\textbf{S4. Feedback helps when the check measures the failure at hand.} Rendering rewards improve the properties they score \cite{starvector_rl25,svgen25}, and verifier loops help relation-heavy diagrams when relations are checked explicitly \cite{diagrambench25,autofigure26}. For SVG, this evidence is still thin. Of the 8 methods with inference-time feedback in Table~\ref{tab:method_matrix}, only RenderLoop, IntroSVG, and SliDer are both peer-reviewed and SVG-native \cite{renderloop26,introsvg26,slider25}. The remaining SVG-native system is a \textsc{T2} preprint whose results remain preliminary \cite{zhang2025see}, and the remaining four systems produce adjacent formats.

\textbf{S5. Cross-paper numbers are comparable only within one protocol.} Scores depend on the renderer, parser strictness, prompt set, backbone, and complexity bin \cite{svgenius25,svgauge25,zhu2026structural,starvector25,omnisvg25}.

\textbf{S6. Pixel-level metrics agree poorly with human judgment, whereas feature-based metrics agree better.} In StarVector's human study, with 1,948 ratings from 30 participants, MSE had weak Spearman correlations with human judgments (0.06 and $-0.10$ in the two reported analyses), DinoScore had correlations of magnitude 0.62 (the sign differs between the two reported analyses), and differences in DinoScore correlated with differences in human scores at 0.76 \cite{starvector25}. SVGauge reports a system-level Spearman correlation of 0.91 for its human-aligned metric against 0.81 for CLIPScore \cite{svgauge25}.

\textbf{S7. Method and benchmark coverage is uneven across domains.} Across the 58 methods, with a dual-domain method counted under each, 21 are general and 21 target icons and illustrations, whereas 8 target diagrams and figures (5 of them in adjacent formats), 4 target animation, 3 target typography, and 2 target documents. Domain-specific benchmarks show a similar concentration \cite{vfig26,slider25,vanim26,lottiegpt26,vecglypher26}.

Table~\ref{tab:family_tradeoffs} condenses the family reviews into one comparison. For each family it records which criteria the generation process addresses directly, which it addresses only partially or through a proxy, and which it leaves to later checks, together with the typical failure and the main evaluation gap. No family addresses all four criteria directly, since broader semantic coverage tends to weaken source regularity, and stronger structural validity tends to narrow task coverage or raise inference cost. As Proposition S4 notes, the family that addresses C3 most directly, inference-time feedback, also rests on the thinnest SVG-native evidence. Comparisons between families are therefore most defensible when they are conditioned on the task and on the failure that matters for it.

\begin{table*}[t]
\centering
\caption{Family-level trade-offs. For each family of Section~\ref{sec:methods}, the generation process addresses a criterion directly ($+$), partially or through a proxy ($\pm$), or leaves it to later checks ($-$). The ratings are our reading of the reported evidence. The systems named are examples, and full membership is given in Table~\ref{tab:method_matrix}.}
\label{tab:family_tradeoffs}
\scriptsize
\setlength{\tabcolsep}{2.4pt}
\renewcommand{\arraystretch}{1.03}
\begin{tabular}{@{}>{\raggedright\arraybackslash}p{0.13\textwidth}>{\raggedright\arraybackslash}p{0.16\textwidth}>{}c>{}c>{}c>{}c>{\raggedright\arraybackslash}p{0.25\textwidth}>{\raggedright\arraybackslash}p{0.25\textwidth}@{}}
\toprule
Family & Example systems & C1 & C2 & C3 & C4 & Typical failure & Main evaluation gap \\
\midrule
V-A1 Reconstruction optimization & DiffVG, LIVE, Optimize \& Reduce & $+$ & $\pm$ & $\pm$ & $-$ & Redundant or fragmented paths, text reproduced as outlines & Editability and hierarchy are rarely measured \\
V-A2 Diffusion and prior guidance & VectorFusion, SVGDreamer++, NeuralSVG & $+$ & $-$ & $\pm$ & $-$ & Path budget fixed in advance, labels drawn as shapes, slow per-sample optimization & Path counts and parser checks are seldom reported, and vector-native variants are rarely compared on C2 \\
V-A3 Sequence and code models & StarVector, OmniSVG, vHector & $\pm$ & $+$ & $\pm$ & $\pm$ & Invalid or truncated code, coordinate drift in long sequences & Few length-binned or relation-aware tests \\
V-B1 Training-time reward & RLRF, Reason-SVG, CTRL-S & $+$ & $\pm$ & $\pm$ & $-$ & Properties left out of the reward are not preserved & Few ablations of reward terms or reports of reward failures \\
V-B2 Inference-time feedback & DiagramAgent\adj, AutoFigure\adj, RenderLoop & $+$ & $\pm$ & $+$ & $\pm$ & Missed errors of the verifier, latency, dependence on the pipeline & Limited reports of verifier coverage, iteration cost, and archival SVG-native evidence \\
V-C1 Recovery & LayerPeeler, SliDer, VFIG & $+$ & $\pm$ & $\pm$ & $\pm$ & Text drawn as paths, reading order lost & No shared protocol for editable recovery \\
V-C2 Editing and editable output & Chat2SVG, RoboSVG, AutoFigure-Edit & $\pm$ & $\pm$ & $\pm$ & $\pm$ & Changes spread to elements that should stay unchanged & Locality is seldom measured \\
V-C3 Animation & VAnim, LottieGPT\adj & $\pm$ & $\pm$ & $\pm$ & $\pm$ & Object identity drifts, flicker between frames & No shared protocol for temporal identity \\
\bottomrule
\end{tabular}
\end{table*}

These propositions and trade-offs motivate the evaluation framework of Section~\ref{sec:evaluation_failure}.

\section{Data, Corpora, and Benchmarks}
\label{sec:data_benchmarks}

Datasets and benchmarks enter Fig.~\ref{fig:scenario} at two points, since corpora train the generator in stage 3 and test suites supply the evidence in stage 7. This section organizes both by the supervision they provide, the tasks they test, and the protocol assumptions behind reported comparisons. Judged by the four criteria, a useful resource records validity, compactness, editability, relations, or workflow constraints along with rendered appearance. Training data has grown from icon corpora and reconstruction pairs to multimodal, instruction-aligned, long-context, and domain-specific SVG collections, and benchmarks have added task suites that test relation correctness, figure readability, and source-level usability.

\subsection{From Icon Corpora to Multimodal SVG Data}

Early resources such as SVG-Icons8 \cite{deepsvg20} supported reconstruction and interpolation in a narrow icon domain, while DiffVG \cite{diffvg20} and Im2Vec \cite{im2vec21} could fit target images without large paired corpora. These early resources and methods measured fidelity and interpolation more readily than text, grouping, or relations. SVG-Stack \cite{starvector25}, MMSVG-2M \cite{omnisvg25}, SVG-1M \cite{svgen25}, HeisenVec \cite{vhector25}, UniSVG \cite{unisvg25}, SVGX-SFT \cite{empowering24}, and SVGX-DwT-10k \cite{reasonsvg25} broaden supervision to multimodal pretraining, instruction following, long-context code, and rationale-guided construction, and InternSVG \cite{internsvg26} extends it to editing, understanding, and animation. Domain resources such as DiagramBench \cite{diagrambench25}, FigureBench \cite{autofigure26}, VFIG \cite{vfig26}, SliDer \cite{slider25}, VAnim \cite{vanim26}, and LottieGPT \cite{lottiegpt26} test relations, text legibility, reading order, hierarchy, and temporal coherence, which icon corpora leave untested.

\subsection{Benchmark Design and Coverage}

SVGenius \cite{svgenius25}, VectorGym \cite{rodriguez-etal-2026-vectorgym}, and InternSVG \cite{internsvg26} treat SVG competence as multitask program modeling that combines generation, editing, understanding, sketching, and complexity stratification. They show which skills carry over, and which failures appear, once outputs grow beyond short icons. Other benchmarks isolate one kind of evidence. SGP-GenBench \cite{SGPGenBench25} checks numeracy, attribute binding, and spatial relations programmatically, while DiagramBench \cite{diagrambench25} and FigureBench \cite{autofigure26} emphasize layout logic, labels, and publication use. VFIG \cite{vfig26} and SliDer \cite{slider25} measure the recovery of text and grouping, the preliminary WildSVG benchmark \cite{terral2026wildsvg} tests logo extraction from cluttered photographs, and VCode \cite{lin2025vcode} tests whether an SVG recoding of an image still supports question answering. VGBench asks multiple-choice questions about SVG, TikZ, and Graphviz code, and zero-shot GPT-4 answers 54.9\% of the SVG questions correctly, against 81.0\% for TikZ and 84.5\% for Graphviz \cite{vgbench24}. Table~\ref{tab:dataset_benchmark_matrix} summarizes these resources by the evidence they provide, with adjacent formats listed separately. Icons and clipart are better represented than dense scientific figures, interface mockups, or editable animation, which affects which families appear strong. Publication status also varies across these resources, and several recent benchmarks remain T2 preprints.

\begin{table*}[t]
\centering
\caption{Datasets and benchmarks for SVG generation, organized by the supervision or evidence they provide. Status as in Table~\ref{tab:method_matrix}. Resources with adjacent output formats (\adj) are listed separately at the bottom, and VGBench, which also covers TikZ and Graphviz, is listed by its SVG part.}
\label{tab:dataset_benchmark_matrix}
\scriptsize
\setlength{\tabcolsep}{2.0pt}
\renewcommand{\arraystretch}{1.02}
\begin{tabular}{@{}>{\raggedright\arraybackslash}p{0.15\textwidth}>{\raggedright\arraybackslash}p{0.075\textwidth}>{\raggedright\arraybackslash}p{0.085\textwidth}>{\raggedright\arraybackslash}p{0.19\textwidth}>{\raggedright\arraybackslash}p{0.21\textwidth}>{}c>{\raggedright\arraybackslash}p{0.2\textwidth}@{}}
\toprule
Resource / source & Type & Scale & Domain and task coverage & Annotation or protocol signal & Status & Main limitation \\
\midrule
SVG-Icons8 with DeepSVG \cite{deepsvg20} & Training & $\sim$100K icons & Icon reconstruction, interpolation, latent editing & Paired SVG icon sequences & T1 & Little text, hierarchy, or domain diversity \\
SVG-Stack \cite{starvector25} & Train, eval & $\sim$2M & Text-to-SVG, image-to-SVG, diagrams & Multimodal SVG supervision with broad primitive coverage & T1 & Prompt alignment stronger than workflow supervision \\
MMSVG-2M \cite{omnisvg25} & Train, eval & 2M & Multimodal generation of complex colored assets & Large-scale text, image, and SVG supervision & T1 & Long sequences hard to compare across papers \\
SVG-1M \cite{svgen25} & Train, eval & 1M & Instruction-following SVG code generation & Instruction-SVG pairs, partial chain-of-thought enrichment & T1 & Limited domain-specific verification \\
SVGX-SFT \cite{empowering24} & Training & Large SFT set & LLM tuning for SVG code and rendering semantics & Instruction tuning for SVG structure & T1 & Narrower task breadth than unified suites \\
SVGX-DwT-10k \cite{reasonsvg25} & Training & 10K & Reasoning-guided SVG generation & SVG with intermediate rationales & T1 & Small scale, rationale quality affects learning \\
HeisenVec \cite{vhector25} & Train, eval & 2.2M & Long-sequence text-to-SVG & Long standardized SVG code with captions & T1 & Hard to align with short-sequence settings \\
UniSVG \cite{unisvg25} & Train, eval & Unified suite & Generation and understanding & Shared multimodal task annotations & T1 & Not designed for workflow-heavy domains \\
InternSVG \cite{internsvg26} & Train, eval & Unified suite & Generation, editing, understanding, animation & Shared task suite across static and temporal SVG & T1 & Broad scope complicates single-score comparison \\
VGBench \cite{vgbench24} & Benchmark & 4,279 QA, 5,845 pairs & Understanding and generation of SVG, TikZ, and Graphviz code & Multiple-choice questions on code, Long-CLIP and FID for generation & T1 & SVG subset limited to icons, without editing \\
SVGenius \cite{svgenius25} & Benchmark & Task suite & Understanding, editing, generation & Complexity-stratified tasks and judges & T1 & Workflow constraints broader than the tasks \\
VectorGym \cite{rodriguez-etal-2026-vectorgym} & Benchmark & Four tasks & Sketch-to-SVG, editing, text-to-SVG, captioning & Human-authored tasks, VLM-judge and similarity scores & T1 & Training rewards and evaluation share assumptions \\
SGP-GenBench \cite{SGPGenBench25} & Benchmark & Symbolic suite & Numeracy, attribute binding, spatial relations & Programmatic checks for symbolic graphics & T1 & Limited to compositional symbolic settings \\
SVGauge \cite{svgauge25} & Evaluator & 2,461 ratings & Human-aligned text-to-SVG scoring & Visual and caption-based semantic similarity & T1 & Does not cover domain-specific criteria \\
SVGloo \cite{zhu2026structural} & Evaluator & Structural metrics & Element contribution, concept attribution, modularity & Leave-one-out rendering of source elements & T2 & Costly, not a semantic or workflow evaluator \\
VCode \cite{lin2025vcode} & Benchmark & Three domains & Image-to-SVG coding of MM-Vet, MMMU, and CV-Bench images & CodeVQA, questions answered from the rendered SVG & T2 & Tests content, not source structure \\
WildSVG \cite{terral2026wildsvg} & Benchmark & Natural, synthetic & SVG extraction under clutter and domain shift & Real-world recovery diagnostics & T2 & Not a text-to-SVG benchmark \\
VFIG \cite{vfig26} & Data, benchmark & Figure set & Complex figure vectorization & Raster-to-SVG supervision for dense figures & T1 & Text and hierarchy remain hard to preserve \\
SliDer \cite{slider25} & Data, benchmark & Slide set & Slide and document derendering & Iterative raster-to-SVG recovery & T1 & Slide-specific assumptions \\
SVGAnim-134k with VAnim \cite{vanim26} & Data, benchmark & 134K & Text-driven SVG animation & Sparse state updates on a persistent SVG tree & T1 & Immature temporal editability metrics \\
\midrule
DiagramBench\adj{} \cite{diagrambench25} & Benchmark & 8 categories & Diagram generation, coding, and editing & Relation-aware tasks and structured checking & T1 & Diagram domain only \\
FigureBench with AutoFigure\adj{} \cite{autofigure26} & Benchmark & 3.3K pairs & Long-form scientific illustration & Publication-oriented generation tasks & T1 & Raster output, costly evaluation \\
TikZero\adj{} \cite{tikzero25} & Method, data & DaTikZv3, ArxivCap & Text-guided TikZ synthesis & Inverse-graphics model with caption adapter & T1 & TikZ-specific \\
LottieGPT\adj{} \cite{lottiegpt26} & Data, benchmark & Lottie set & Lottie animation generation & Hierarchy- and keyframe-aware tokens & T1 & Lottie validity differs from SVG validity \\
\bottomrule
\end{tabular}
\end{table*}

\subsection{Protocol Fragmentation}

Reported metrics are as fragmented as the benchmarks. SSIM \cite{ssim04}, LPIPS \cite{lpips18}, DINOv2 \cite{dinov2_24}, DreamSim \cite{dreamsim23}, CLIP similarity \cite{clip21}, and CLIPScore \cite{clipscore21} depend on the task setting, reference construction, backbone, and prompt distribution. StarVector \cite{starvector25}, OmniSVG \cite{omnisvg25}, SVGen \cite{svgen25}, and RLRF \cite{starvector_rl25} add SVG-specific signals such as token length, code efficiency, or integrity rate, but define them differently. SVGenius \cite{svgenius25}, SVGauge \cite{svgauge25}, SVGloo \cite{zhu2026structural}, and SGP-GenBench \cite{SGPGenBench25} make parser validity, human-aligned ranking, structural diagnostics, or symbolic correctness part of the protocol. A ranking across papers is credible only when the task, renderer, prompt set, backbone, and validity checks match, and otherwise a reported gain holds only within its own protocol. No single protocol yet covers visual fidelity, source validity, compactness, structural correctness, editability, and workflow utility together. Section~\ref{sec:evaluation_failure} defines these metrics and analyzes what each can and cannot detect.

\section{Evaluation Framework and Failure Taxonomy}
\label{sec:evaluation_failure}

This section specifies stage 7 of Fig.~\ref{fig:scenario}. Each of the first three subsections defines the metrics it discusses and explains what they measure, and the section ends with a failure taxonomy and a reporting standard. Two SVGs can render alike while differing greatly in code length, grouping, reuse, or editability, and a program can match a target image closely while failing in another renderer or resisting revision, so evaluation has to look past the rendering. The evidence comes in four types. Some results are \emph{reported} directly, such as parser success or compactness statistics \cite{starvector25,omnisvg25,svgen25,starvector_rl25}. Some are \emph{benchmark-defined}, because a suite decides which failures become measurable \cite{svgenius25,SGPGenBench25,diagrambench25,autofigure26}. Some are \emph{mechanism-derived}, following from known limits such as numeric fragility \cite{vhector25,ogezi2026tokens} or supervision through the rendering \cite{vectorfusion23,svgdreamer24}. The rest are \emph{workflow-derived}, appearing when an SVG enters editing, figure, document, or animation pipelines \cite{autofigureedit26,internsvg26,vanim26,lottiegpt26}. Table~\ref{tab:evaluation_failure_taxonomy} uses these evidence types to organize the main failure modes.

\subsection{Rendered-Output and Semantic Metrics}
\label{sec:eval_render}

\textit{Definitions.} Let $\hat I$ be the rendering of a candidate and $I^\ast$ a reference image with $N$ pixels. The mean squared error is $\mathrm{MSE}=\frac1N\sum_{p}(\hat I_p-I^\ast_p)^2$. SSIM compares local means, variances, and covariances of $\hat I$ and $I^\ast$ in sliding windows and equals 1 for identical images \cite{ssim04}. LPIPS is a distance between deep features of the two images, calibrated to human similarity judgments \cite{lpips18}. DINO similarity, called DinoScore in StarVector, is the cosine similarity between DINOv2 embeddings of $\hat I$ and $I^\ast$ \cite{dinov2_24,starvector25}, and DreamSim learns an image similarity from human judgments of synthetic image pairs \cite{dreamsim23}. For a text condition $y$, CLIPScore is
\begin{equation}
\mathrm{CLIPScore}(\hat I,y)=w\cdot\max\big(\cos(E_I(\hat I),E_T(y)),\,0\big),
\label{eq:clipscore}
\end{equation}
where $E_I$ and $E_T$ are the CLIP image and text encoders and $w=2.5$ \cite{clipscore21,clip21}. SVGauge combines similarity in a SigLIP feature space with the semantic similarity between a caption of $\hat I$ and the prompt, and it is calibrated on 2,461 human ratings \cite{svgauge25}.

\textit{Meaning.} All of these metrics observe only $\hat I$. MSE, SSIM, and LPIPS measure visual fidelity to a reference, DINO and DreamSim measure perceptual identity, and CLIPScore and SVGauge measure how well the rendering matches the prompt at a coarse level. None of them can tell whether the file parses in another renderer, how many paths produced the picture, or whether a specific relation holds, so they bear on fidelity and on part of C3, while C1, C2, and C4 need the checks in Sections~\ref{sec:eval_program} and~\ref{sec:eval_structure}.
They are informative in reconstruction-heavy settings, where the question is whether $R(v)$ stays close to a reference, but they describe the rendering and not the program. Proposition S6 shows that these metrics agree with human judgment to very different degrees. In open-ended generation, several valid decompositions can look acceptable while differing in structure, so reference-based fidelity is less informative. Human-aligned evaluators such as SVGauge give a stronger signal for preference and coarse semantic plausibility, and structural diagnostics such as SVGloo probe the contribution of source elements \cite{svgauge25,zhu2026structural}. Both remain indirect measures of task success. A diagram can score well globally while an edge connects the wrong nodes or a label is unreadable, and a scientific figure can look convincing while failing the requirements that matter most to authors and editors. A paper that reports only prompt alignment or rendered preference therefore says little about its outputs as source, however good the renderings look \cite{svgen25,svgauge25,zhu2026structural}.

\subsection{Program-Level Validity and Compactness}
\label{sec:eval_program}

\textit{Definitions.} For $M$ candidates, the validity rate is
\begin{equation}
\mathrm{Val}=\frac1M\sum_{i=1}^{M}\mathbb 1\big[\mathrm{Parse}(\tilde v_i)\neq\bot\ \wedge\ \mathrm{vis}\big(R(v_i)\big)=1\big],
\label{eq:validity}
\end{equation}
where $\mathrm{vis}(\cdot)$ is 1 if the rendering contains visible content and 0 otherwise, and the second condition is checked only when the parse succeeds. SVGen, RLRF, SVGenius, and SGP-GenBench report this rate in various forms \cite{svgen25,starvector_rl25,svgenius25,SGPGenBench25}. Compactness is measured by the token length $|\tau(\tilde v)|$ under a specified tokenizer, the number of paths or elements, the file size, or the relative length deviation $\lvert\ell(\tilde v)-\ell(v_{\mathrm{ref}})\rvert/\ell(v_{\mathrm{ref}})$ from a reference program, on which code-efficiency rewards build \cite{starvector25,omnisvg25,starvector_rl25}. Numeric stability is measured by reporting any of these metrics per bin of sequence length, as the 8k, 16k, and 32k comparison of vHector does \cite{vhector25}, and by checking whether intended closed contours remain closed.

\textit{Meaning.} The validity rate measures C1 directly but depends on the parser and renderer. Compactness metrics are proxies for C2. A low path count is necessary for easy editing but not sufficient, since a compact file can still group unrelated objects or flatten text into outlines.
A file may be syntactically valid and still render blank, hide critical elements, or fail in another renderer because of unsupported features, missing references, or a misconfigured viewport, so a reported validity score should specify the parser and renderer behind it. Length-binned reporting shows whether a method that works on short icons degrades on dense figures, where small coordinate errors open contours or misalign components \cite{vhector25,ogezi2026tokens}. A model that reaches acceptable similarity through hundreds of redundant segments has not produced an SVG suitable for downstream editing \cite{diffvg20,vectorfusion23,svgdreamer24}.

\subsection{Structural, Domain, and Temporal Metrics}
\label{sec:eval_structure}

\textit{Definitions.} SVGloo measures the contribution of each element $e_k$ by leaving it out,
\begin{equation}
\Delta(e_k)=S\big(R(v),r\big)-S\big(R(v\setminus e_k),r\big),
\label{eq:loo}
\end{equation}
where $S$ is a similarity to a reference $r$, implemented with CLIP image similarity \cite{zhu2026structural}. Positive values mark helpful elements, values near zero mark redundant ones, and negative values mark elements whose removal improves the result. Relation and count accuracy is the fraction of required relations, counts, or attribute bindings that hold, checked by program analysis in SGP-GenBench or by task checkers in DiagramBench \cite{SGPGenBench25,diagrambench25}. Three further quantities have no shared definition yet, and we give the forms we recommend. Edit locality for an edit that should change only the element set $A$ is the fraction of elements outside $A$ whose attributes are unchanged, so recoloring Model in Fig.~\ref{fig:scenario} should leave Data, Output, and both arrows untouched. Label legibility is the character error rate of OCR on the rendered labels against the intended text, together with the smallest font size in final units. Temporal identity is the fraction of objects that keep the same SVG element across frames, reported alongside per-frame quality.

\textit{Meaning.} Among the metrics reviewed here, these are the ones that evaluate the relational part of C3 and the requirements of C4. Leave-one-out contributions reveal redundant or harmful elements and complement compactness for C2. Relation accuracy tests what a diagram means, locality measures whether unedited elements remain intact, legibility tests whether a figure can be printed, and temporal identity tests whether an animation can be edited as objects rather than as frames.

Grouping, reuse, layering, and locality together decide whether an SVG supports later revision or only one-shot display \cite{autofigureedit26,internsvg26,zhu2026structural}, and partial completion adds the requirement that existing source be preserved while missing content is filled in \cite{wang2025robosvg}. A change that keeps the rendering plausible but breaks reusable definitions, merges unrelated groups, or perturbs unaffected elements is still a failure. For diagrams, scientific figures, and documents, DiagramBench, FigureBench, SGP-GenBench, VFIG, and SliDer indicate that object counts, attribute binding, legibility, reading order, and relations often matter more than global appearance \cite{diagrambench25,autofigure26,SGPGenBench25,vfig26,slider25}. For animation, a valid asset must also keep object identity, editable temporal structure, and coherent motion, so static renderability is only a necessary condition \cite{vanim26,lottiegpt26,internsvg26}.

\subsection{Failure Taxonomy and Minimum Reporting Standard}
\label{sec:reporting_standard}

Table~\ref{tab:evaluation_failure_taxonomy} links each recurring failure to the criterion it violates, the evidence needed to detect it, and the families most exposed to it. No single metric family covers all of them. Rendered-output metrics measure visual plausibility, program-level checks measure syntax and compactness, and workflow-aware checks are needed for relations, locality, document structure, and temporal coherence, so a sound evaluation combines evidence from several rows. The family profiles of Section~\ref{sec:methods} and Table~\ref{tab:family_tradeoffs} indicate which failures each family is most exposed to, and an evaluation suite should probe those failures for the method under study.

\begin{table*}[t]
\centering
\caption{Failure taxonomy for SVG generation. Each failure is linked to the criterion it violates, the evidence that detects it, and the families most exposed to it.}
\label{tab:evaluation_failure_taxonomy}
\scriptsize
\setlength{\tabcolsep}{2.2pt}
\renewcommand{\arraystretch}{1.02}
\begin{tabular}{@{}>{\raggedright\arraybackslash}p{0.14\textwidth}>{\raggedright\arraybackslash}p{0.18\textwidth}>{\raggedright\arraybackslash}p{0.12\textwidth}>{\raggedright\arraybackslash}p{0.16\textwidth}>{\raggedright\arraybackslash}p{0.17\textwidth}>{\raggedright\arraybackslash}p{0.17\textwidth}@{}}
\toprule
Failure mode (criterion) & Observable symptom & Evidence type & Affected tasks or families & Diagnostic metric or test & Why it matters \\
\midrule
Invalid or blank render (C1) & Parse failure, missing references, invisible objects & Reported, benchmark-defined & Code synthesis, editing, recovery & Validity rate (Eq.~\eqref{eq:validity}), renderability check & Execution validity is a first-class property of source \\
Numeric drift and path instability (C1, C2) & Coordinate jumps, open contours, distorted geometry in long sequences & Mechanism-derived, reported & Sequence models, long-context generation & Length-binned metrics, path-continuity check & Small token errors can cause large displacements \\
Redundant or fragmented geometry (C2) & Many short paths, overlap, bloated source & Reported, workflow-derived & Optimization, prior guidance, recovery & Path count, token length, leave-one-out contribution & Visual similarity can hide poor editability \\
Semantic or relational mismatch (C3) & Wrong count, attribute, relation, or object & Benchmark-defined, reported & Text-to-SVG, diagrams, figures & Relation and count accuracy, CLIP-style alignment, human judgment & Global plausibility does not ensure local correctness \\
Text or document illegibility (C4) & Overlapping glyphs, wrong reading order, outlined or tiny labels & Benchmark-defined, workflow-derived & Figures, slides, UI, recovery & OCR character error rate, minimum font size, review & Workflow use depends on readable, editable text \\
Broken hierarchy or edit locality (C2, C4) & Change spreads, groups lost, reusable parts broken & Workflow-derived, reported & Editing, agentic generation, recovery & Locality ratio, hierarchy inspection, post-edit validity & Source must support predictable revision \\
Temporal inconsistency (C4) & Identity drift, flicker, unstable keyframes & Benchmark-defined, reported & Animation & Temporal identity, per-frame quality, review & Per-frame quality is insufficient for editable motion \\
\bottomrule
\end{tabular}
\end{table*}

We distill the analysis into a Minimum Reporting Standard (MRS) with seven items that papers should report alongside numeric results: (1) the parser and renderer, with versions, used for C1, (2) the backbone and resolution of each perceptual metric, (3) the prompt set and reference construction behind alignment metrics, (4) at least one compactness measure for C2, (5) relation, count, or task checks for C3 and C4 whenever the domain requires them, (6) results per complexity bin, such as token length, and (7) the publication status of every compared result. The MRS specifies the protocol details needed for other researchers to reconstruct a comparison from existing metrics. Without these details, results from different papers cannot be compared reliably even when the metrics themselves are sound.

\section{Domain Requirements and Open Challenges}
\label{sec:domain_challenges}

The domain axis specifies the requirements of criterion C4 (stage 6 of Fig.~\ref{fig:scenario}). Domain requirements determine which program properties matter in an authoring, communication, or deployment workflow. The same rendering can be adequate for an icon and unusable for a diagram with wrong relations, a scientific figure with unreadable labels, an interface with lost hierarchy, or an animation with drifting objects. Domain analysis thus specifies how the quality function $Q$ of Eq.~\eqref{eq:svg_program_object} depends on the task and on later editing.

\subsection{Domain-Conditioned Quality}

C1 is a baseline in every domain, and icons and logos emphasize compact geometry, recognizability, and style control. Diagrams and scientific figures add relation correctness, legible text, and conventional layout. Documents, slides, and interfaces require reading order, alignment, component grouping, and compatibility with authoring tools. Glyphs require contour precision and character identity, and animation adds temporal correspondence and editable keyframes. Table~\ref{tab:domain_requirement_matrix} lists, for each domain, the representative resources, requirements, typical failures, evidence needed, and current gaps.

\begin{table*}[t]
\centering
\caption{Domain requirements for SVG generation, relating each domain to the requirements and failures that most strongly shape its workflow value. \adj{} adjacent output format.}
\label{tab:domain_requirement_matrix}
\scriptsize
\setlength{\tabcolsep}{1.8pt}
\renewcommand{\arraystretch}{1.02}
\begin{tabular}{@{}>{\raggedright\arraybackslash}p{0.11\textwidth}>{\raggedright\arraybackslash}p{0.18\textwidth}>{\raggedright\arraybackslash}p{0.19\textwidth}>{\raggedright\arraybackslash}p{0.17\textwidth}>{\raggedright\arraybackslash}p{0.17\textwidth}>{\raggedright\arraybackslash}p{0.13\textwidth}@{}}
\toprule
Domain & Representative resources & Primary requirements & Typical failure exposure & Evaluation evidence needed & Current gap \\
\midrule
Icons, logos, clipart & DeepSVG \cite{deepsvg20}, SVG-Stack \cite{starvector25}, SVGenius \cite{svgenius25} & Recognizable shape, compact paths, style control, renderability & Redundant geometry, prompt mismatch & Renderability, perceptual preference, path count, code length & Little pressure on text, relations, or post-edit structure \\
Diagrams and symbolic graphics & DiagramBench\adj{} \cite{diagrambench25}, SGP-GenBench \cite{SGPGenBench25}, TikZero\adj{} \cite{tikzero25} & Node-edge relations, counts, spatial logic, attribute binding & Relational mismatch, label errors, broken layout & Relation checker, task scoring, human or model review & Few SVG-native relation validators \\
Scientific figures and charts & AutoFigure\adj{} \cite{autofigure26}, VFIG \cite{vfig26}, AutoFigure-Edit \cite{autofigureedit26} & Legible text, data-to-visual consistency, publication conventions, editable groups & Illegible text, wrong label binding, hierarchy loss & Legibility checks, figure review, locality tests & Few shared metrics of publication utility \\
Documents and slides & SliDer \cite{slider25}, layout surveys \cite{layoutGenerationSurvey23,graphicLayoutGeneration24} & Reading order, alignment, text preservation, reusable groups & Wrong reading order, cluttered layers, text loss & Recovery checks, layout similarity, hierarchy inspection & Resemblance can hide weak recovery \\
UI and layout graphics & Layout surveys \cite{layoutGenerationSurvey23,graphicLayoutGeneration24}, InternSVG \cite{internsvg26} & Component hierarchy, alignment, spacing, tool compatibility & Broken grouping, inconsistent spacing & Layout constraints, grouping checks, post-edit validity & Few UI-specific SVG benchmarks \\
Fonts and glyphs & DeepVecFont \cite{deepvecfont21}, Word-As-Image \cite{wordasimage23}, VecGlypher \cite{vecglypher26} & Character identity, contour quality, style consistency & Distorted contours, wrong glyph, spacing errors & Character recognition, contour regularity, typography review & Few metrics for editable typography \\
Animation & LiveSketch \cite{livesketch24}, VAnim \cite{vanim26}, LottieGPT\adj{} \cite{lottiegpt26}, InternSVG \cite{internsvg26} & Object identity, editable keyframes or updates, coherent motion & Identity drift, flicker, unstable source & Temporal identity, motion consistency, review & No shared temporal protocol \\
Recovery in the wild & VFIG \cite{vfig26}, SliDer \cite{slider25}, WildSVG \cite{terral2026wildsvg} & Robust extraction, text and layer recovery & Lost hierarchy, clutter sensitivity & Recovery protocol, grouping and text checks & Robustness unevenly measured \\
\bottomrule
\end{tabular}
\end{table*}

\subsection{Domain Profiles}

Icons, logos, and clipart isolate basic SVG properties such as path regularity, color control, renderability, and recognizable semantics. A system tuned on icon prompts may succeed under optimization or diffusion guidance without ever facing relation correctness or text legibility, which require discrete structure, hierarchy, or explicit checks. Icon benchmarks therefore evaluate a limited correctness profile rather than general SVG competence.

Diagrams, scientific figures, and charts move the target from appearance to structured communication. DiagramBench and SGP-GenBench test relations, object counts, attribute binding, and spatial constraints \cite{diagrambench25,SGPGenBench25}, while AutoFigure, VFIG, and AutoFigure-Edit cover the construction, recovery, and editing of publication figures \cite{autofigure26,vfig26,autofigureedit26}. A plausible drawing still fails if an arrow connects the wrong nodes, a label is unreadable, a legend is detached from its marks, or the grouping prevents later revision. In these domains, validity cannot be separated from semantic and relational alignment.

Documents, slides, and interface graphics add layout constraints. Layout surveys and generators such as LayoutGAN, LayoutTransformer, and BLT treat spatial composition as a structured generation problem \cite{layoutGenerationSurvey23,graphicLayoutGeneration24,layoutgan19,layouttransformer21,blt22}. SVG generation inherits these constraints and adds source-level requirements, since objects must remain grouped for selection, editing, reuse, and export. SliDer and InternSVG indicate that layout recovery, component hierarchy, and text preservation should be evaluated jointly \cite{slider25,internsvg26}.

Typography and animation are two specialized boundaries of the field. DeepVecFont, Word-As-Image, and VecGlypher indicate that vector glyph generation must preserve character identity, contour continuity, and style consistency in the editable source \cite{deepvecfont21,wordasimage23,vecglypher26}. Qwen-SVG typesets multilingual text as text elements while drawing calligraphic glyphs as path outlines \cite{zhang2026qwensvgunifiedvisionlanguageaudiogeneration}. LiveSketch, VAnim, LottieGPT, and InternSVG treat static renderability as only a necessary condition for animation, since a useful temporal asset also needs stable object identity, interpretable updates or keyframes, and coherent motion \cite{livesketch24,vanim26,lottiegpt26,internsvg26}.

\subsection{Cross-Domain Technical Bottlenecks}

First, long sequences expose coordinate drift and unstable dense layouts that short icon sequences hide \cite{vhector25,internsvg26,ogezi2026tokens}, and these failures grow in scientific figures and animations, where one small error propagates through many elements. Second, differentiable optimization and diffusion guidance can accumulate redundant paths while the rendering improves \cite{diffvg20,vectorfusion23,svgdreamer24}, and editing systems then inherit poor grouping and bloated code that make local revision unpredictable. Third, agentic systems and symbolic benchmarks show the value of planning, rendering, and revision loops \cite{diagrambench25,autofigure26,SGPGenBench25,reasonsvg25}, and they also leave open whether an improvement comes from the base model, the planner, the verifier, or the task decomposition. Across these domains, the hard part has moved from producing the right appearance to keeping the source verifiable and editable under each domain's constraints.

\subsection{Open Challenges}

\textit{Uneven benchmark coverage.} Benchmarks still cover some domains and complexity regimes much better than others, and their reports need to disclose task complexity, renderer assumptions, source-quality checks, and domain-specific validators. The gap is widest for relation-heavy graphics. Five of the eight diagram and figure methods in Table~\ref{tab:method_matrix} produce adjacent formats, and DiagramBench and FigureBench are adjacent as well (Table~\ref{tab:dataset_benchmark_matrix}), so SVG-native benchmarks with relation checks are needed.

\textit{Editability as a measured property.} Protocols should test whether an SVG keeps meaningful groups, supports local changes without global corruption, and stays compatible with authoring tools after revision, for example with the locality and leave-one-out measures of Section~\ref{sec:eval_structure} \cite{autofigureedit26,wang2025robosvg,svgenius25,zhu2026structural}.

\textit{Long-context and numeric modeling.} Coordinate serialization still makes geometry brittle in dense professional graphics \cite{vhector25,ogezi2026tokens}. A small coordinate error that is tolerable in clipart can break a chart axis or misalign an interface component, which makes numeric representations that respect geometry, such as continuous coordinate decoding, a direct target.

\textit{Verifier reliability as an evaluation target.} Protocols should report verifier coverage, missed failure cases, iteration cost, and sensitivity to reward design, especially for diagrams and scientific figures, where relation errors escape rendered-output preference \cite{diagrambench25,autofigure26,SGPGenBench25,reasonsvg25}.

\textit{Temporal and interactive workflows.} Animation and interactive editing require protocols for object identity, temporal editability, layout persistence, and source regularity after edits \cite{vanim26,lottiegpt26}.

A generated SVG is reliable only when its source stays usable under the constraints of the domain where it is used.

\section{Conclusion}
\label{sec:conclusion}

This survey examined SVG generation as structured visual program synthesis. Its main claim is that syntax and renderability, compact and editable source structure, semantic and relational alignment, and domain or workflow validity should be evaluated together, because each is a different way in which a generated program can fail. We brought methods, data resources, evaluation protocols, failure analysis, and domain requirements together under these four criteria.

Classifying the 58 methods of our corpus by task, mechanism, feedback loop, and domain shows how the reviewed methods have changed over the review window. Differentiable rendering made geometric optimization tractable, diffusion guidance expanded semantic coverage, autoregressive code models turned SVG into an executable target, and feedback-driven and agentic systems moved rendering, checking, repair, and tool use into training and inference. The main research problem is how to generate source programs whose structure remains reliable under editing, validation, and downstream use.

Benchmark papers should report domain-specific checks, source-quality diagnostics, renderer and parser assumptions, verifier coverage, and edit locality, in addition to prompt alignment and visual preference. Method papers should relate their representation choices to the failures they are most likely to produce. SVG generation is a concrete test case for controllable multimodal generation, because visual quality, symbolic structure, and practical use must all hold for the same output.
\raggedbottom
\bibliographystyle{ieeetr}
\bibliography{ref}

\end{document}